\AddToHook{class/article/after}{\RequirePackage{stfloats}}
\documentclass[10pt,twocolumn,letterpaper]{article}
\usepackage[textwidth=6.875in,textheight=8.875in,top=0.95in,columnsep=0.3125in]{geometry}
\usepackage[T1]{fontenc}
\usepackage{lmodern,tgtermes,microtype}
\usepackage{amsmath,amssymb,graphicx}
\usepackage[dvipsnames,table]{xcolor}
\usepackage{array,tabularx,makecell,multirow,booktabs}
\usepackage[most]{tcolorbox}
\usepackage[font=small,labelfont=bf,labelsep=period]{caption}
\usepackage{subcaption}
\usepackage[shortlabels,inline]{enumitem}
\usepackage{titlesec,xspace}
\usepackage[numbers,sort&compress]{natbib}
\definecolor{linkblue}{HTML}{235475}
\usepackage[pdfusetitle,breaklinks,colorlinks,allcolors=linkblue]{hyperref}
\graphicspath{{figure/}}

\titleformat{\section}{\large\bfseries}{\thesection}{0.6em}{}
\titleformat{\subsection}{\normalsize\bfseries}{\thesubsection}{0.6em}{}
\titlespacing*{\section}{0pt}{11pt plus 3pt minus 2pt}{5pt plus 1pt}
\titlespacing*{\subsection}{0pt}{8pt plus 2pt minus 1pt}{4pt plus 1pt}
\setlist{noitemsep,topsep=2pt,leftmargin=*}
\makeatletter
\renewcommand{\@maketitle}{%
  \vspace*{9pt}%
  \begin{center}
    {\Large\bfseries \@title\par}
    \ifx\@author\@empty\else
      \vspace{13pt}%
      {\large\begin{tabular}[t]{c}\@author\end{tabular}\par}
    \fi
  \end{center}
  \vspace{0.5em}%
  \par\noindent\begin{minipage}{\textwidth}
    \centering
    \includegraphics[width=\linewidth]{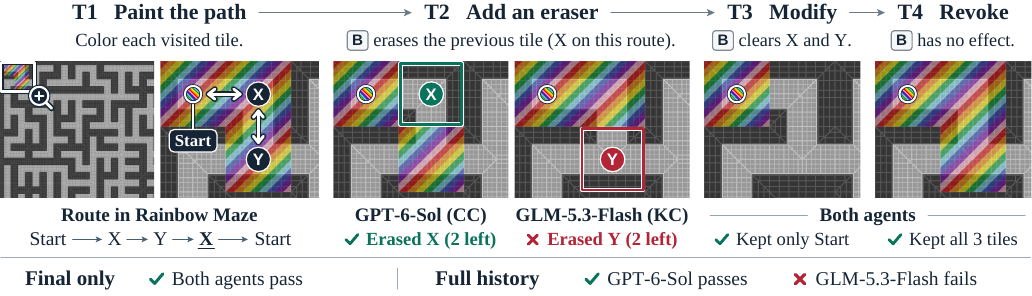}\par
    \captionsetup{font=small,skip=5pt,hypcap=false}
    \captionof{figure}{\textbf{Final evaluation can miss earlier failures.} We replay the same route in each version of Rainbow Maze. At T2, pressing B should erase X, the last tile visited before returning to Start. GPT-6-Sol erases X and GLM-5.3-Flash erases Y, yet both builds leave two tiles colored. T4 removes the eraser, so both builds pass the final check. CC and KC denote Claude Code and Kimi Code.}
    \label{fig:lifecycle}
  \end{minipage}\par
  \vspace{8pt}}
\makeatother

\renewenvironment{abstract}{%
  \par{\centering\normalfont\large\bfseries\abstractname\par}%
  \nobreak\vspace{6pt plus 5pt}%
  \fontsize{9.15}{10.63}\selectfont\noindent\itshape\ignorespaces
}{\par}

\newcommand{\eg}{\emph{e.g.}\xspace}
\definecolor{tableyesgreen}{HTML}{008000}
\definecolor{tablenored}{HTML}{D00000}
\definecolor{tableciteblue}{HTML}{000080}
\newcommand{\yesmark}{\textcolor{tableyesgreen}{\ensuremath{\checkmark}}}
\newcommand{\nomark}{\textcolor{tablenored}{\ensuremath{\times}}}
\newcommand{\benchcite}[1]{{\hypersetup{citecolor=tableciteblue}\textcolor{tableciteblue}{(\citeauthor{#1},~\citeyear{#1})}}}

\title{GameEvoBench: Evaluating Multimodal Coding Agents under Evolving \texorpdfstring{\\}{ }Game Requirements}
\author{%
  Xinyi Zhou\textsuperscript{1,3}\quad
  Yi Li\textsuperscript{2,*}\quad
  Weiheng Li\textsuperscript{3,*}\quad
  Yipeng Wei\textsuperscript{2}\quad
  Hongda Li\textsuperscript{4}\\
  Shuo Sun\textsuperscript{2}\quad
  Yajiao Wang\textsuperscript{2}\quad
  Yu Lei\textsuperscript{2}\quad
  Hongcheng Gao\textsuperscript{5,3,\textdagger,\textdaggerdbl}\\[0.45em]
  {\normalsize \textsuperscript{1}Beihang University\quad
   \textsuperscript{2}University of Chinese Academy of Sciences\quad
   \textsuperscript{3}Zhiman AI}\\
  {\normalsize \textsuperscript{4}Tongji University\quad
   \textsuperscript{5}Tsinghua University}\\[0.2em]
  {\small \textsuperscript{*}Equal contribution\qquad
   \textsuperscript{\textdagger}Corresponding author\qquad \textsuperscript{\textdaggerdbl}Project Lead}%
}
\hypersetup{pdfauthor={Xinyi Zhou, Yi Li, Weiheng Li, Yipeng Wei, Hongda Li, Shuo Sun, Yajiao Wang, Yu Lei, Hongcheng Gao}}
\date{}
\begin{document}
\maketitle
\begin{abstract}
Game development is a continual process of building interacting gameplay mechanics while keeping their program logic, runtime behavior, and visual feedback consistent. As design requirements evolve, mechanics may be added, revised, or withdrawn, so verification needs to evolve with each version rather than simply evaluating the final game. However, existing game development benchmarks typically target a single mechanic or a complete game, with requirements and verification that never change. We therefore introduce GameEvoBench, a benchmark for evaluating multimodal coding agents under evolving game requirements. It comprises 360 multi-turn tasks derived from open-source Godot projects, each progressing through three to nine stages, where every stage builds on the previous one with a new request. At each stage, we verify the delivered version against all active requirements, checking that requested changes are implemented, earlier behavior is preserved, and withdrawn mechanics have no effect. For this verification, we design executable behavioral validators paired with a vision-language model that judges gameplay screenshots. Experiments show that even frontier models struggle to stay correct at every stage. To address this, we introduce Active Specification Memory, which makes the current requirements explicit at each stage and improves their performance. In addition, fine-tuning an open-source model on development trajectories collected from our tasks substantially improves its performance on external game development benchmarks.
GameEvoBench and its evaluation code are available at \url{https://zhouthic13.github.io/GameEvoBench-website/}.
\end{abstract}

\section{Introduction}
\label{sec:introduction}

Coding agents have progressed from function-level code generation~\cite{chen2021humaneval,jain2025livecodebench} to resolving repository-level issues~\cite{jimenez2024swebench,yang2024sweagent,wang2025openhands} and operating in specialized environments~\cite{gao2026engiworld,gao2026embodiedlab}. Games are a representative and challenging setting for multimodal software development. A game is not a single program but a set of tightly coupled systems: a single mechanic spans input handling, game state, scene composition, assets, and the feedback shown to the player, distributed across many scripts, scenes, and resource files~\cite{chi2026gamedev,lewis2011whats}. Building one requires understanding how program logic, game scenes, and visual assets interact, and its correctness lies not only in code but in how the game behaves and looks when played~\cite{luo2026gamecraft,zhang2026webgamebench}.

Existing benchmarks capture only parts of this setting. Software engineering benchmarks~\cite{jimenez2024swebench,zan2025multiswebench,zhao2025commit0} evaluate coding agents on repository-level tasks, but their code is less tightly coupled than a game, their inputs and outputs are text only, and their correctness is defined by unit tests. Game development benchmarks~\cite{chi2026gamedev,luo2026gamecraft,zhang2026webgamebench} bring in the multimodal setting, but they issue all requirements in a single request and evaluate a single delivery. Real game development, in contrast, is iterative~\cite{murphyhill2014cowboys,politowski2021gameproblems,chen2026gamexpert,huang2026play2code}: designers build a playable version, then add mechanics, revise rules, and try out features that are later withdrawn, each change landing on a project that already exists (Fig.~\ref{fig:lifecycle}).

This difference matters for what an agent is asked to do. When all requirements are given up front, an agent can plan the whole implementation in advance and leave room for features it knows are coming, so later requirements rarely force changes to earlier work. When requirements arrive one stage at a time, the agent cannot anticipate them: a new rule may contradict a mechanic it has already built, and a feature it implemented two stages ago may have to be removed without breaking the systems now coupled to it. Developing a game over a long horizon requires modifying existing, coupled implementations under changes that could not be planned for, a capability that single-request evaluation does not exercise.

We introduce \textbf{GameEvoBench}, a benchmark for multi-stage game development under evolving requirements. We curate feature- and system-level tasks from 271 open-source Godot projects and convert them into 360 tasks of three to nine stages. Requirements are organized into stages according to their dependencies, and the tasks cover \textsc{Add}, \textsc{Modify}, and \textsc{Revoke} operations. Each request describes only the change at the current stage, so the agent must itself track which earlier requirements remain in force. The agent continues from its own preceding implementation, making earlier engineering decisions consequential for later development and requiring it to revisit and reorganize existing functionality as requirements change.

Every stage is evaluated against the requirements active at that point, including temporary mechanics that no longer exist in the final project. In Rainbow Maze (Fig.~\ref{fig:lifecycle}), one agent erases the wrong tile at Stage~2 even though the number of colored tiles is correct. Stage~3 changes the eraser to clear all eligible tiles at once, and Stage~4 removes it entirely, so testing the final game alone cannot reveal the error. We combine programmatic behavioral validators with a vision-language judge of visual evidence aligned with interaction events, both collected from the same frozen project. Behavioral checks verify input responses, state transitions, resource changes, and scene lifecycles; visual checks assess whether the corresponding feedback is visible, consistent with the game state, and updated when the required behavior changes. Together, they assess newly requested functionality, the preservation of still-valid behavior, and withdrawal conditions at every stage. We report success over complete tasks, individual stages, and final deliveries, together with requirement-level diagnostics of adaptation and regression.

Our contributions are as follows:

\begin{itemize}

\item We introduce \textbf{GameEvoBench}, a sandboxed, executable benchmark for long-horizon game development under evolving requirements. It comprises 360 tasks with 1,979 stages built in real Godot projects, where agents continuously adapt persistent implementations to dependency-aware additions, modifications, and revocations.
\item We develop a stage-wise evaluation protocol that combines behavioral validation in the Godot engine with VLM-based judgment of player-visible feedback to assess new functionality, preserved behavior, and withdrawn mechanics.

\item We evaluate six frontier configurations and show final-only evaluation overestimates them, with failures concentrated on changes to existing functionality. A simple specification-memory baseline improves continual development, and fine-tuning on our verified trajectories transfers to external game development benchmarks.

\end{itemize}

\section{Related Work}
\label{sec:related_work}

\begin{table*}[t]
\newcommand{\benchmodeonly}{\textcolor[HTML]{A05E10}{\raisebox{-.05em}{\scalebox{1.19}{\ensuremath{\circ}}}}}
\caption[Comparison of game development benchmarks.]{Comparison of game development benchmarks.
In tasks with evolving requirements, users add, revise, or withdraw requirements across turns on the same project.
Behavioral checks may use tests or model judgments.
\yesmark{} indicates reported support, \benchmodeonly{} support in selected modes only, and \nomark{} no reported support in the setting shown.
\yesmark\textsuperscript{*} marks benchmarks that score intermediate versions against a fixed goal.}
\label{tab:game_benchmark_comparison}
\label{tab:positioning}
\centering
\footnotesize
\setlength{\tabcolsep}{3pt}
\renewcommand{\arraystretch}{1.04}
\begin{tabular*}{\textwidth}{@{}l@{\extracolsep{\fill}}*{7}{c}@{}}
\toprule[0.85pt]
& \multicolumn{3}{c}{\textbf{Task Protocol}}
& \multicolumn{4}{c}{\textbf{Evaluation}} \\
\cmidrule(lr){2-4}\cmidrule(l){5-8}
\textbf{Benchmark}
& \textbf{Runtime}
& \makecell{\textbf{Editing a}\\\textbf{supplied project}}
& \makecell{\textbf{Evolving}\\\textbf{requirements}}
& \makecell{\textbf{Runtime}\\\textbf{behavior}}
& \makecell{\textbf{Visual}\\\textbf{output}}
& \makecell{\textbf{Intermediate}\\\textbf{versions scored}}
& \makecell{\textbf{Preservation}\\\textbf{checks}} \\
\midrule
V-GameGym \benchcite{zhang2026vgamegym}
& Pygame & \nomark & \nomark & \yesmark & \yesmark & \nomark & \nomark \\
JamBench \benchcite{sun2026jamer}
& Godot & \benchmodeonly & \nomark & \yesmark & \nomark & \nomark & \nomark \\
GameDevBench \benchcite{chi2026gamedev}
& Godot & \yesmark & \nomark & \yesmark & \nomark & \nomark & \nomark \\
GameEngineBench \benchcite{la2026gameengine}
& Unreal & \yesmark & \nomark & \yesmark & \nomark & \nomark & \nomark \\
GameCraft-Bench \benchcite{luo2026gamecraft}
& Godot & \nomark & \nomark & \yesmark & \yesmark & \nomark & \nomark \\
GameASG-Bench \benchcite{zhang2026gameasg}
& Web & \nomark & \nomark & \yesmark & \nomark & \nomark & \nomark \\
A2Z GameSpec \benchcite{lee2026a2z}
& Web & \nomark & \nomark & \yesmark & \yesmark & \yesmark\rlap{\textsuperscript{*}} & \nomark \\
SWE-Game \benchcite{chen2026swegame}
& Godot/Unity & \benchmodeonly & \nomark & \yesmark & \benchmodeonly & \nomark & \benchmodeonly \\
GameXpert / GameOpt \benchcite{chen2026gamexpert}
& Web & \yesmark & \yesmark & \yesmark & \yesmark & \nomark & \yesmark \\
CEGame-Bench \benchcite{dong2026cegame}
& 5 engines & \nomark & \nomark & \yesmark & \yesmark & \nomark & \nomark \\
PlaytestArena / Play2Code \benchcite{huang2026play2code}
& Web & \nomark & \nomark & \yesmark & \yesmark & \yesmark\rlap{\textsuperscript{*}} & \nomark \\
GameLogicBench \benchcite{che2026gamelogicbench}
& Godot & \benchmodeonly & \nomark & \yesmark & \nomark & \nomark & \benchmodeonly \\
\midrule
\textbf{GameEvoBench}
& Godot & \yesmark & \yesmark & \yesmark & \yesmark & \yesmark & \yesmark \\
\bottomrule[0.85pt]
\end{tabular*}
\end{table*}

\noindent\textbf{Game development benchmarks.}
Unlike agents that play existing games~\cite{wang2024voyager,tan2024cradle,paglieri2025balrog,zhang2025videogamebench} or neural models that simulate them~\cite{bruce2024genie,valevski2025gamengen},
game-development benchmarks evaluate agents across project editing,
complete-game creation, and iterative refinement.
GameDevBench studies tutorial-derived modifications to existing Godot
projects~\cite{chi2026gamedev}.
GameCraft-Bench evaluates complete-game generation through replayed
interactions and multimodal judgments~\cite{luo2026gamecraft}, while
CEGame-Bench studies complete-game creation across multiple production
engines~\cite{dong2026cegame}.
To assess gameplay correctness, GameLogicBench checks game rules at
individual simulation ticks and calibrates its evaluator using
alternative correct implementations and faulty
variants~\cite{che2026gamelogicbench}.
A2Z GameSpec-Bench organizes interdependent design requirements into
contracts and evaluates specification faithfulness through source
inspection, scenario replay, and adaptive playtesting~\cite{lee2026a2z}.
Iterative development is studied through both playtesting feedback~\cite{gao2026miciusflash} and
successive user requests.
Play2Code pairs a game-generation agent with a GUI playtester to refine
games across rounds~\cite{huang2026play2code}.
GameXpert-Bench's GameOpt track maintains the agent's project across
successive user requests and evaluates the final game against accumulated
requirements and regression criteria~\cite{chen2026gamexpert}.
GameEvoBench scores each version against all active requirements (Table~\ref{tab:game_benchmark_comparison}).

\noindent\textbf{Development under evolving requirements.}
Interactive, project-level, and multi-turn coding benchmarks study iterative development~\cite{yang2023intercode,wang2024mint,li2024devbench,zhao2025commit0,wen2026mtac,wu2026swetogether,li2026weavecode}. EvoCode-Bench keeps the agent's workspace across changing specifications and checks new and earlier behavior with cumulative tests~\cite{shen2026evocodebench}. FeatureLoop distinguishes requirement additions from failure reports, to study completion, repair, and preservation~\cite{feng2026featureloop}. EvoGenUI-Bench evaluates successive revisions of web interfaces through browser interaction and screenshots~\cite{peng2026evogenuibench}. GameEvoBench brings requirement evolution to games, where one change can affect input handling, shared state, scenes, and player-visible feedback. It checks every stage against explicit additions, modifications, and withdrawals with both behavioral and visual tests.

\noindent\textbf{Multimodal code generation and evaluation.}
Visual coding benchmarks compare generated code against rendered
targets such as webpages~\cite{si2025design2code,yun2024web2code,li2024sketch2code,xiao2024interaction2code},
charts~\cite{yang2025chartmimic,wu2024plot2code}, and visual software
issues~\cite{yang2025swebenchmultimodal}, and model-based judges are used to score open-ended outputs~\cite{zheng2023judging,chen2024mllmjudge}.
They score static renderings or short interactions against a fixed
target, whereas game feedback must track changing state and requirements.

\section{GameEvoBench}
\label{sec:gameevobench}
\label{sec:construction}

\begin{figure*}[t]
\centering
\includegraphics[width=\textwidth]{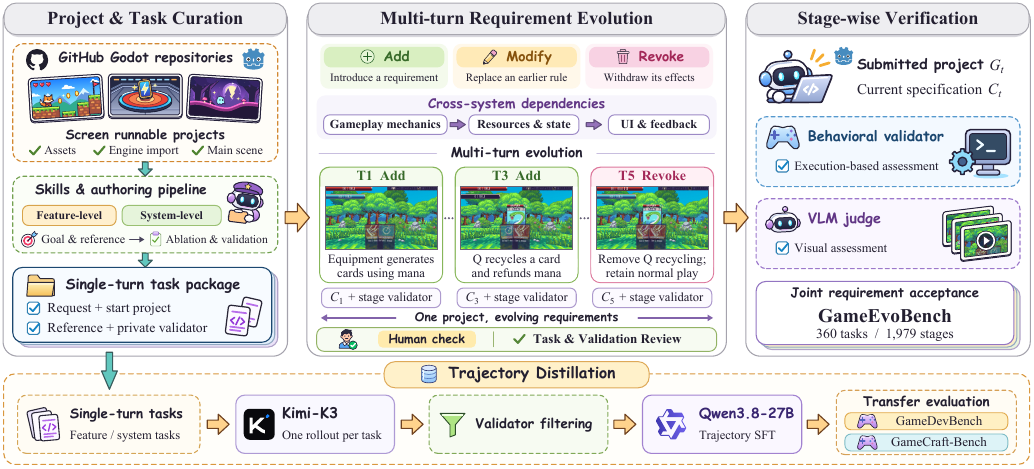}
\caption{\textbf{Overview of GameEvoBench.}
Agents update the same Godot project as requirements change. We evaluate each version against all active requirements. A vision-language model checks player-visible feedback for submissions that pass the behavioral tests. Separately, we fine-tune Qwen3.8-27B on verified single-turn trajectories and evaluate transfer on two external benchmarks.}
\label{fig:overview}
\end{figure*}

Figure~\ref{fig:overview} summarizes our task construction, stage-wise evaluation, and trajectory distillation pipeline. We also introduce Active Specification Memory (ASM), a simple baseline that keeps the still-active requirements explicit for the agent (Sec.~\ref{sec:asm}).

\subsection{Task Definition}
\label{sec:task_definition}

\noindent\textbf{Development histories.} GameEvoBench evaluates coding agents on multi-turn game development under evolving requirements.
A task is a development history
$\tau=(G_0,\mathcal{C}_0,\{(u_t,\mathcal{C}_t)\}_{t=1}^{T})$,
where $G_0$ is a supplied Godot project, $\mathcal{C}_0$ specifies baseline behaviors to preserve, and each user request $u_t$ is paired with the requirements $\mathcal{C}_t$ effective at that turn. A project comprises its source code, scenes, assets, and configuration. Requirements describe game mechanics, interactions among systems, and associated player-visible feedback. Each turn corresponds to an external development request and may involve multiple editing, execution, and debugging steps.

\noindent\textbf{Evolving requirements.} The active specification $\mathcal{C}_t$ is a set of requirement versions. A request may combine \textsc{Add}, \textsc{Modify}, and \textsc{Revoke} operations: introducing a requirement, replacing an earlier version, or withdrawing an active requirement. Let $\mathcal{X}_t$ and $\mathcal{I}_t$ contain the requirement versions deactivated and introduced at turn $t$, respectively. The active specification evolves as
\begin{equation}
\mathcal{C}_t =
\bigl(\mathcal{C}_{t-1}\setminus\mathcal{X}_t\bigr)
\cup\mathcal{I}_t .
\label{eq:gameevo_requirement_update}
\end{equation}
Requirements not superseded or withdrawn remain active. When a request requires a feature to be removed or disabled, $\mathcal{I}_t$ includes the corresponding conditions under which its observable effects must cease.

\noindent\textbf{Sequential interaction and evaluation.} Requests are revealed sequentially. At turn $t$, the agent $\mathcal{A}$ receives $u_t$ and uses the Godot environment $\mathcal{E}$ to update its preceding project, retaining its development context $H_{t-1}$. Let $M_t$ denote any specification memory provided by the harness:
\begin{equation}
G_t \leftarrow
\mathcal{A}\bigl(G_{t-1},H_{t-1},u_t,M_t;\mathcal{E}\bigr).
\label{eq:gameevo_project_update}
\end{equation}

In the Standard condition, the agent receives only the current request ($M_t=\varnothing$). With ASM, the harness additionally provides $M_t$, a summary of the active requirements compiled from public task materials. Both retain $H_{t-1}$, including conversation and self-authored notes. Each submitted project becomes the starting point for the next turn. The goal is to maintain a playable project throughout the development history. At each turn, the submitted version must pass evaluation against all requirements currently in force, including temporary requirements while they remain active, preserve earlier behavior that remains valid, and ensure that any withdrawn behavioral or visual effects no longer occur. Stage-specific validators assess runtime behavior and relevant visual feedback against the corresponding specification. Each submitted version receives its own evaluation outcome; subsequent repairs are reflected in later versions.

\subsection{Benchmark Construction}
\label{sec:task_curation}

We collect and screen Godot projects, then use coding agents to construct single-turn tasks and extend them into multi-stage development histories. We review the resulting tasks and validators for consistency.

\noindent\textbf{Source project collection.}
We start from existing open-source Godot projects rather than blank templates, so each task inherits real dependencies among input handling, game state, events, and player-visible feedback. We collected 599 public GitHub repositories and screened them in a unified Godot environment for asset availability, engine import, and main-scene execution, then manually checked for an operable gameplay loop. This process retained 271 repositories.

\noindent\textbf{Single-Turn Task Construction.} From the retained projects, we author tasks at two scopes. \emph{Feature-level} tasks target a single end-to-end gameplay interaction, from the triggering player input to the resulting state change and player-visible feedback. A card-dragging task may require selecting a target, settling the card's cost, and updating the deck. \emph{System-level} tasks integrate several mechanisms coupled through shared state, resources, events, or scene lifecycles. For each task, we implement a reference project that works from the game's actual entry point. We then derive the starting project by removing the target mechanisms and the code that connects them to the rest of the game. A task is retained only if the starting project runs and preserves unrelated behavior, the reference implementation passes the private validator, and the starting project fails it.

\begin{figure*}[!t]
\centering
\includegraphics[width=\textwidth]{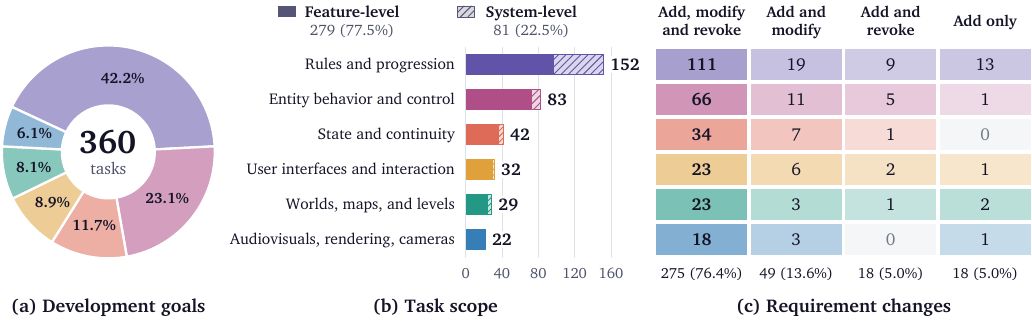}
\caption{\textbf{Task composition of GameEvoBench.} (a) Distribution of tasks by primary development goal. (b) Feature-level (solid) and system-level (hatched) task counts. (c) Task counts by combination of requirement changes across stages. Shading reflects within-row proportions on a nonlinear scale, with gray denoting zero.}

\label{fig:benchmark_statistics}
\vspace{-6pt}
\end{figure*}

\noindent\textbf{Multi-Turn Task Construction.}
\label{sec:history_construction}
For each selected task, we keep its starting project and final development goal, and split the implementation into stages based on functional dependencies. Each stage supports an executable scenario that uses only the functionality introduced so far. Beyond incremental additions, we introduce early rule versions and temporary mechanics that are later modified or revoked. For example, a temporary continuous-placement mode may be revoked while ordinary single-tower placement must keep working. Requirement versions track which obligations remain active, and dependency relations identify the downstream requirements affected by each change. For every \textsc{Modify} and \textsc{Revoke}, we record a \emph{witness}, an interaction sequence whose expected outcome differs before and after the change. Each stage pairs a public request $u_t$ describing the current change with a hidden active specification $\mathcal{C}_t$, a stage-specific reference project, and a private validator. Reference projects implement temporary mechanics while they are active, and the final reference meets the original development goal.

\noindent\textbf{Quality Control and Human Review.}\label{sec:quality_control} For each source task, we verified that the reference implementation passed the private validator. The starting project had to run and preserve unrelated behavior while failing the checks for the requested functionality. We also tested the validators on valid alternative implementations and variants with targeted defects. Human reviewers examined every task's public requests in sequence, checking for missing prerequisites and ambiguity about which behaviors to preserve, modify, or remove. We revised the instructions for eight tasks and rechecked all 48 stages of those tasks (Appendix~\ref{app:specification_review}).

\subsection{Stage-wise Evaluation}
\label{sec:evaluation}
\label{sec:evaluation_settings_metrics}

Each submitted project $G_t$ is frozen and evaluated against its active specification $\mathcal{C}_t$, covering the current change, earlier requirements that remain active, baseline behaviors, and withdrawal conditions. Each requirement is mapped to one or more behavioral or visual acceptance conditions, evaluated on the same checkpoint. Evaluation outcomes are attached to individual submissions throughout the history.

\noindent\textbf{Behavioral validation.}
Validators exercise player inputs and check state transitions, resource updates, and downstream outcomes through the integration paths required by the task. Tests follow gameplay scenarios available at the current stage. For withdrawn mechanics, they re-trigger the former entry point and verify that the retired effect ceases while the surrounding behavior remains functional.

\noindent\textbf{Requirement-grounded visual judgment.}
Behavioral validation may miss absent or misleading visual feedback. For stages passing behavioral validation, we use GPT-6-Sol as a vision-language judge~\cite{zheng2023judging,chen2024mllmjudge} to assess whether visual evidence from task-specific interactions satisfies the active requirements and matches the game state, allowing equivalent implementations. Each visual failure is re-checked against the logged game state. We report behavioral scores as our main results and separately assess the effect of confirmed visual vetoes (Sec.~\ref{sec:visual_verification}).

\noindent\textbf{Evaluation metrics.}
Let $s_{i,t}\in\{0,1\}$ indicate that every active requirement in $\mathcal{C}_{i,t}$ passes at stage $t$ of history $i$, and let $f_i\in\{0,1\}$ indicate that the final saved project passes a separate validator that checks only the final development goal. Over $N$ histories with $T_i$ stages each, our primary metric is $\mathrm{Full}=\frac{1}{N}\sum_{i=1}^{N}\prod_{t=1}^{T_i}s_{i,t}$, the fraction of histories in which every stage passes. We also report
$\mathrm{Stage}=\frac{1}{N}\sum_{i=1}^{N}
\frac{1}{T_i}\sum_{t=1}^{T_i}s_{i,t}$
and $\mathrm{Final}=\frac{1}{N}\sum_{i=1}^{N}f_i$, which evaluates only the final project, as conventional single-turn benchmarks do. Stages that are not reached or cannot be resolved count as failures. A history that times out is judged on its last saved project. To locate failures, Table~\ref{tab:main} also reports requirement-level pass rates: \textbf{Active} over all active requirements, \textbf{Add}, \textbf{Modify}, and \textbf{Revoke} over the requirements introduced, modified, or withdrawn at that stage, and \textbf{Retain} over unchanged requirements that passed at the previous stage. Each is averaged within a history and then across histories; full definitions are in the supplementary material.

\noindent\textbf{Human Validation of Visual Judgments.}
We evaluate VLM judge reliability on 240 visual acceptance criteria sampled from 60 stage submissions. Using three-class annotations, the VLM achieves 90.42\% agreement with human consensus (Cohen's $\kappa = 0.839$), comparable to inter-annotator agreement (91.25\%, $\kappa = 0.855$). The annotation protocol and detailed results are provided in the Appendix.

\begin{table*}[t]
\centering
\caption{Behavioral results on GameEvoBench in the Standard setting (\%). Darker shading indicates higher scores within each column. \emph{Reasoning} lists the requested effort level or the provider's documented default. See Sec.~\ref{sec:evaluation} for metric definitions.}
\label{tab:main}
\begingroup
\small\setlength{\tabcolsep}{2pt}\renewcommand{\arraystretch}{0.95}
\begin{tabularx}{\textwidth}{@{}lc*{8}{>{\centering\arraybackslash}X}}
\toprule
& & \multicolumn{3}{c}{Artifact success} & \multicolumn{5}{c}{Requirement compliance} \\
\cmidrule(lr){3-5}\cmidrule(lr){6-10}
Model & Reasoning & Full & Stage & \textbf{Final} & Active & Add & Modify & Revoke & Retain \\
\midrule
\rowcolor{gray!12}
\multicolumn{10}{l}{\textit{Kimi Code}} \\
\raisebox{-.17ex}{\includegraphics[width=1.15em,height=1.15em,keepaspectratio]{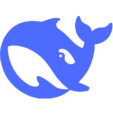}}\hspace{.35em}DeepSeek-V4.1-Flash-1017 & High & \cellcolor{teal!26}46.7 & \cellcolor{teal!26}62.8 & \cellcolor{teal!27}59.4 & \cellcolor{teal!28}73.7 & \cellcolor{teal!28}72.8 & \cellcolor{teal!27}74.6 & \cellcolor{teal!29}80.5 & \cellcolor{teal!28}90.2 \\

\raisebox{-.17ex}{\includegraphics[width=1.15em,height=1.15em,keepaspectratio]{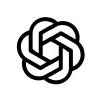}}\hspace{.35em}GPT-6-Sol & High & \cellcolor{teal!30}51.4 & \cellcolor{teal!30}65.8 & \cellcolor{teal!30}62.5 & \cellcolor{teal!30}75.4 & \cellcolor{teal!27}72.4 & \cellcolor{teal!30}76.7 & \cellcolor{teal!30}82.2 & \cellcolor{teal!30}91.9 \\

\raisebox{-.17ex}{\includegraphics[width=1.15em,height=1.15em,keepaspectratio]{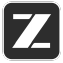}}\hspace{.35em}GLM-5.3-Flash & Max & \cellcolor{teal!16}36.7 & \cellcolor{teal!17}57.3 & \cellcolor{teal!11}45.6 & \cellcolor{teal!19}67.2 & \cellcolor{teal!19}68.1 & \cellcolor{teal!19}68.1 & \cellcolor{teal!20}68.4 & \cellcolor{teal!17}83.0 \\
\raisebox{-.17ex}{\includegraphics[width=1.15em,height=1.15em,keepaspectratio]{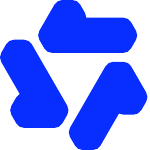}}\hspace{.35em}Qwen3.8-27B & Default (xhigh) & \cellcolor{teal!0}5.0 & \cellcolor{teal!0}24.0 & \cellcolor{teal!0}10.0 & \cellcolor{teal!0}28.0 & \cellcolor{teal!0}35.7 & \cellcolor{teal!0}16.5 & \cellcolor{teal!0}10.9 & \cellcolor{teal!0}36.9 \\
\midrule
\rowcolor{gray!12}
\multicolumn{10}{l}{\textit{Claude Code}} \\

\raisebox{-.17ex}{\includegraphics[width=1.15em,height=1.15em,keepaspectratio]{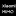}}\hspace{.35em}MiMo-V2.6-Flash & High & \cellcolor{teal!15}34.7 & \cellcolor{teal!14}54.9 & \cellcolor{teal!14}48.3 & \cellcolor{teal!16}65.1 & \cellcolor{teal!12}65.0 & \cellcolor{teal!19}67.8 & \cellcolor{teal!22}71.3 & \cellcolor{teal!18}83.6 \\

\raisebox{-.17ex}{\includegraphics[width=1.15em,height=1.15em,keepaspectratio]{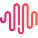}}\hspace{.35em}MiniMax-M3 & Default & \cellcolor{teal!4}23.1 & \cellcolor{teal!4}48.2 & \cellcolor{teal!4}38.9 & \cellcolor{teal!4}56.0 & \cellcolor{teal!4}61.0 & \cellcolor{teal!4}55.7 & \cellcolor{teal!4}44.8 & \cellcolor{teal!4}74.0 \\

\raisebox{-.17ex}{\includegraphics[width=1.15em,height=1.15em,keepaspectratio]{figure/mark-openai.pdf}}\hspace{.35em}GPT-6-Sol & High & \cellcolor{teal!28}49.4 & \cellcolor{teal!29}65.4 & \cellcolor{teal!28}60.3 & \cellcolor{teal!29}74.3 & \cellcolor{teal!30}73.7 & \cellcolor{teal!27}73.9 & \cellcolor{teal!28}78.7 & \cellcolor{teal!28}90.3 \\
\bottomrule
\end{tabularx}
\endgroup
\end{table*}

\subsection{Benchmark Statistics}
\label{sec:benchmark_statistics}

GameEvoBench comprises 360 multi-turn tasks spanning 1,979 stages. The number of stages per task ranges from 3 to 9, with a mean of 5.50 and a median of 5. The 279 feature-level and 81 system-level tasks account for 1,531 and 448 stages, respectively. Among the six primary development goals shown in Fig.~\ref{fig:benchmark_statistics}(a--b), the largest category is \textit{Rules and progression} (42.2\%), followed by \textit{Entity behavior and control} (23.1\%).
As shown in Fig.~\ref{fig:benchmark_statistics}(c), 95.0\% of tasks involve modifying or revoking at least one existing requirement. The remaining 5.0\% consist entirely of additions to the specification. All~three operations (Add, Modify, and Revoke) occur in 76.4\% of tasks overall. This proportion ranges from 71.9\% to 81.8\% across the six development goals.

\subsection{Active Specification Memory}
\label{sec:asm}
As development progresses, the conversation history accumulates requirements that may have been revised or withdrawn, while the evolving project may retain errors from earlier stages. The agent must therefore distinguish what the game should currently do from what it already does.
In the Standard setting, the agent must infer the active requirements from its interaction history and the latest request. We introduce Active Specification Memory (ASM), a harness-maintained, non-parametric memory~\cite{packer2023memgpt,park2023generative,shinn2023reflexion} for tracking evolving requirements. At each stage $t$, the harness compiles $M_t$ from public task materials released so far and provides it alongside the current request. This context helps the agent track requested changes, requirements that remain in force, and effects that must cease following a revocation. The specification evolves independently of the agent's implementation, so unmet requirements carry over from one stage to the next unless a later request explicitly revises or withdraws them.

\section{Experiments}
\label{sec:experiments}

\subsection{Setup}
\label{sec:experimental_setup}

We evaluate six models across seven configurations using two coding-agent harnesses, Kimi Code (KC) and Claude Code (CC), with reasoning settings listed in Table~\ref{tab:main}. With Qwen3.8-27B as a baseline, we focus our analysis on the six configurations that use frontier models. Each task runs in an isolated Godot sandbox where the agent edits, runs, and debugs the project with runtime feedback. Requests are issued one stage at a time, and the project and conversation carry forward. We freeze each submission for evaluation and hide outcomes from the agent. Each task has a four-hour budget of active solver time. Each configuration runs once per task, with further details in the Appendix.

\subsection{Main Results}
\label{sec:agent_performance}

\begin{figure}[!t]
\centering
\includegraphics[width=\columnwidth]{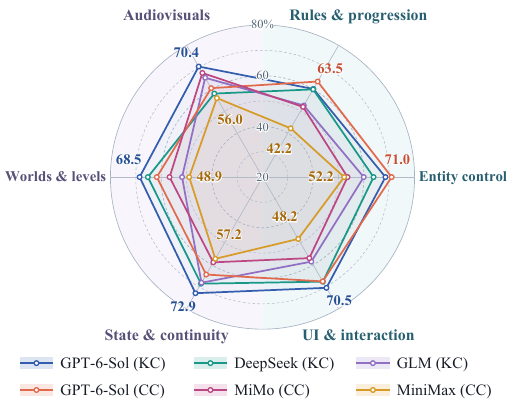}
\caption{Stage success by goal. Labels show the highest and lowest scores on each axis, colored by configuration. }
\label{fig:category_radar}\vspace{-6pt}
\end{figure}
Table~\ref{tab:main} shows that sustained correctness remains challenging. Full ranges from 23.1\% to 51.4\%, and even the best configuration, GPT-6-Sol with KC, completes just over half of its histories despite 65.8\% Stage success. Stage success also varies substantially across development goals (Fig.~\ref{fig:category_radar}).

\noindent\textbf{Final-only evaluation hides these failures.}
Final exceeds Full by 8.9 to 15.8 points across the six frontier configurations, so a correct final project does not imply a correct development history. Final-only evaluation can even reverse rankings. MiMo-V2.6-Flash scores above GLM-5.3-Flash on Final (48.3\% vs.\ 45.6\%) but below it on Full.

\begin{figure}[t]
\centering
\includegraphics[width=\columnwidth]{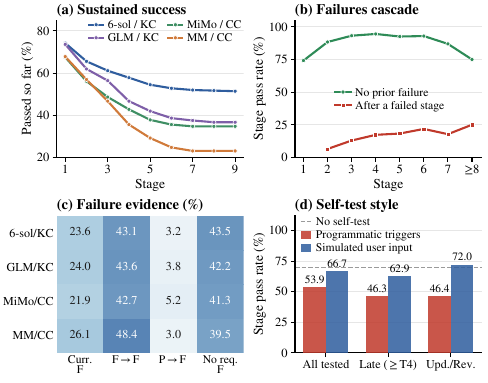}
\caption{\textbf{Failure dynamics under evolving requirements.} (a) Histories that have passed every stage so far. (b) Stage pass rate with and without an earlier failed stage. (c) Share of failed stages in which the current request fails (Curr.~F), an earlier failure persists (F$\to$F), a passing requirement breaks (P$\to$F), or no single requirement can be blamed, \eg, the game does not start (No req.~F). (d) Stage pass rate by self-test style; the dashed line marks stages without self-tests. Panels (b) and (d) use GPT-6-Sol with KC. MM: MiniMax.}
\label{fig:evolution_dynamics}
\end{figure}

\subsection{Failures Accumulate as Requirements Evolve}
\label{sec:evolution_analysis}
\label{sec:scope_length}

Figure~\ref{fig:evolution_dynamics} shows how failures emerge and persist across stages.

\noindent\textbf{Revising existing requirements separates agents.}
Adding features is similarly hard for all agents, whose Add scores span 12.7 points. Changes to existing requirements are not. The spread grows to 21.0 points on Modify and 37.4 on Revoke, where GPT-6-Sol (KC) reaches 82.2\% and MiniMax-M3 44.8\%. Weaker agents often keep a replaced rule in effect or leave a withdrawn mechanic reachable.

\noindent\textbf{Failures cascade and are rarely repaired.}
Of the histories that pass the first stage, 30.7--66.0\% fail a later one. For GPT-6-Sol with KC, the share of histories that have passed every stage so far falls from 74.2\% after the first stage to 51.4\% at the end (Fig.~\ref{fig:evolution_dynamics}a). Once a stage fails, subsequent stages in the same history are much less likely to pass (Fig.~\ref{fig:evolution_dynamics}b). Only 5.4--20.5\% of failed requirements that stay unchanged pass at the next stage.

\noindent\textbf{Earlier features break together, not one by one.}
Between 8.1\% and 26.0\% of satisfied, unchanged requirements no longer pass at the next stage. Yet few of these are clean regressions. Among failed stages, 42.7--48.4\% contain a requirement that already failed at the previous stage and still fails (F$\to$F), while at most 5.2\% contain one that passed before and now fails (P$\to$F) (Fig.~\ref{fig:evolution_dynamics}c). Most lost requirements can no longer be checked at all, because a change stops the project or a shared subsystem from running.

\begin{table}[t]
\caption{Full (\%) by task scope and history length.
Darker cells indicate higher scores.}
\centering
\begingroup
\footnotesize
\setlength{\tabcolsep}{2pt}
\renewcommand{\arraystretch}{1.08}
\begin{tabularx}{\columnwidth}{
  @{}l*{6}{>{\centering\arraybackslash}X}
}
\toprule
& \multicolumn{3}{c}{Feature-level}
& \multicolumn{3}{c}{System-level} \\
\cmidrule(lr){2-4}\cmidrule(l){5-7}
Model & All & $\leq$5 & $\geq$6
      & All & $\leq$5 & $\geq$6 \\
\midrule
GPT-6-Sol (KC)
  & \cellcolor{teal!30}60.2 & \cellcolor{teal!33}66.7 & \cellcolor{teal!26}52.7
  & \cellcolor{teal!11}21.0 & \cellcolor{teal!12}23.4 & \cellcolor{teal!9}17.6 \\
DeepSeek-V4.1 (KC)
  & \cellcolor{teal!26}52.7 & \cellcolor{teal!28}56.0 & \cellcolor{teal!24}48.8
  & \cellcolor{teal!13}25.9 & \cellcolor{teal!15}29.8 & \cellcolor{teal!10}20.6 \\
GLM-5.3 (KC)
  & \cellcolor{teal!22}43.4 & \cellcolor{teal!26}51.3 & \cellcolor{teal!17}34.1
  & \cellcolor{teal!7}13.6 & \cellcolor{teal!9}17.0 & \cellcolor{teal!4}8.8 \\
GPT-6-Sol (CC)
  & \cellcolor{teal!28}56.6 & \cellcolor{teal!31}62.0 & \cellcolor{teal!25}50.4
  & \cellcolor{teal!12}24.7 & \cellcolor{teal!14}27.7 & \cellcolor{teal!10}20.6 \\
MiMo-V2.6 (CC)
  & \cellcolor{teal!21}41.2 & \cellcolor{teal!25}49.3 & \cellcolor{teal!16}31.8
  & \cellcolor{teal!6}12.3 & \cellcolor{teal!7}14.9 & \cellcolor{teal!4}8.8 \\

MiniMax-M3 (CC)
  & \cellcolor{teal!14}28.0 & \cellcolor{teal!18}36.7 & \cellcolor{teal!9}17.8
  & \cellcolor{teal!3}6.2 & \cellcolor{teal!5}10.6 & \cellcolor{teal!0}0.0 \\

\bottomrule
\end{tabularx}
\endgroup

\label{tab:scope_length}
\end{table}
\noindent\textbf{Difficulty grows with scope and length.}
Across the six frontier configurations, Full is 21.8--39.2 points lower on system-level than on feature-level tasks (Table~\ref{tab:scope_length}). The gap in first-stage pass rates is 17.7--31.3 points. Within each scope, histories with six or more stages score lower than those with at most five in all six configurations. Since failures rarely recover, each added stage is another chance to fail.

\begin{table}[!t]
\caption{Effect of active specification memory (ASM) on all tasks.
Gray values give the change relative to Standard.}
\centering
\begingroup
\footnotesize
\setlength{\tabcolsep}{2pt}
\renewcommand{\arraystretch}{1.047}
\begin{tabularx}{\columnwidth}{
  @{}ll*{3}{>{\centering\arraybackslash}X}@{}
}
\toprule
Model & Setting & Full & Stage & Final \\
\midrule
GPT-6-Sol (KC)
  & Standard & 51.4 & 65.8 & 62.5 \\
  & + ASM    & \textbf{55.0}\,{\color{gray}\scriptsize(+3.6)}
             & \textbf{69.1}\,{\color{gray}\scriptsize(+3.3)}
             & \textbf{64.7}\,{\color{gray}\scriptsize(+2.2)} \\
\midrule
DeepSeek-V4.1 (KC)
  & Standard & 46.7 & 62.8 & 59.4 \\
  & + ASM    & \textbf{50.3}\,{\color{gray}\scriptsize(+3.6)}
             & \textbf{64.5}\,{\color{gray}\scriptsize(+1.6)}
             & \textbf{60.6}\,{\color{gray}\scriptsize(+1.1)} \\
\bottomrule
\end{tabularx}
\endgroup
\label{tab:asm}
\end{table}
\begin{table}[!t]
  \centering
  \caption{Effect of visual verification.
  Behavioral success $\rightarrow$ success after visual vetoes (\%). }
  \label{tab:visual_verification}
  \footnotesize
  \setlength{\tabcolsep}{4pt}
  \renewcommand{\arraystretch}{1.047}
  \setlength{\defaultaddspace}{\dimexpr(\aboverulesep+\lightrulewidth+\belowrulesep)/3\relax}
  \begin{tabular*}{\columnwidth}
    {@{\extracolsep{\fill}}lccc@{}}
    \toprule
    Model & Full & Stage & Final \\
    \midrule
    GPT-6-Sol (KC)
      & 51.4 $\to$ 48.9
      & 65.8 $\to$ 64.9
      & 62.5 $\to$ 62.2 \\
    \addlinespace
    DeepSeek (KC)
      & 46.7 $\to$ 46.1
      & 62.8 $\to$ 62.7
      & 59.4 $\to$ 59.2 \\
    \addlinespace
    GLM-5.3 (KC)
      & 36.7 $\to$ 36.4
      & 57.3 $\to$ 57.2
      & 45.6 $\to$ 45.0 \\
    \addlinespace
      MiMo (CC)
      & 34.7 $\to$ 34.4
      & 54.9 $\to$ 54.8
      & 48.3 $\to$ 47.5 \\
    \bottomrule
  \end{tabular*}
\end{table}

\begin{figure*}[!t]
    \centering
    \includegraphics[width=\textwidth]{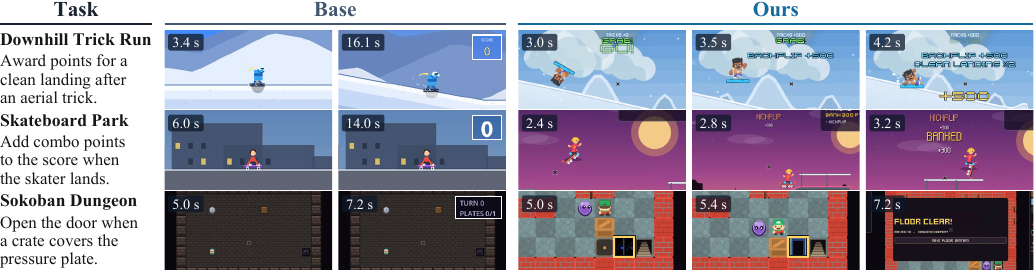}
    \caption{\textbf{Qualitative comparisons on GameCraft-Bench.} Each row shows independent replays of games generated for the same task by the base model (left) and its fine-tuned model (right).}
    \label{fig:gamecraft-action-replays}
\end{figure*}

\subsection{Cross-Stage Composition Is the Bottleneck}
\label{sec:interaction_composition}
To find the cause, we inspect the failed stages of GPT-6-Sol with KC. The dominant failure is not forgetting an old requirement but \emph{cross-stage interaction composition}. Agents implement the requested state change, yet do not keep it reachable through the interface under interaction states left by earlier rounds. Importing a session must also work while a promotion overlay from an earlier round is still open, and pausing must also work while a selection gesture is in progress. In a chess task, the agent implemented import and passed its own 48-assertion test, but the leftover overlay blocked the import dialog for a real player. In a shooter task, pressing Pause during a right-button selection neither paused the game nor cancelled the selection.

\noindent\textbf{Agents test the code, not the player's path.}
Before submitting, agents often write their own test scripts. These tests take two forms. Some call the game function behind a control directly, for example the handler that runs an import. Others reproduce what a player does, such as clicking the on-screen button. Only the second form passes through the game's input handling, so only it notices when a leftover overlay covers the button. Across the 1,290 stages in which the agent wrote such tests, stages checked only by direct function calls pass 53.9\% of the time, against 66.7\% for stages checked with simulated player input ($\chi^2$ test, $p<10^{-3}$; Fig.~\ref{fig:evolution_dynamics}d). The gap widens in later stages (46.3\% vs.\ 62.9\%) and in stages that modify or revoke a requirement (46.4\% vs.\ 72.0\%), where new behavior must coexist with old. This analysis is observational and covers one configuration. Stages with no self-test pass at 70.0\%, suggesting that agents may test more often on harder stages. In both examples, the agent also inspected screenshots of the end state. A screenshot can show the expected result even when a player cannot reach it. Maintaining correctness across stages therefore requires agents to track which earlier requirements still apply and verify the affected behavior through actual player interactions.

\subsection{Effect of ASM}
\label{sec:asm_ablation}
Table~\ref{tab:asm} compares each model with and without ASM (Sec.~\ref{sec:asm}) holding the user requests, harness, time budget, and evaluation protocol fixed. ASM improves all three metrics for both models, raising Full by 3.6 points in each case. The gains are smaller for Stage (1.6--3.3 points) and Final (1.1--2.2 points). Making the contract explicit therefore helps, but it does not close the gap. The remaining failures lie in implementing and re-validating changes through the interface, which matches the self-test analysis. Even with ASM, both models fail at least one stage on nearly half of the tasks.

\begin{table}[!t]
\caption{Transfer results. GDB: GameDevBench task success (\%). GCB: GameCraft-Bench mean score.}
\label{tab:utility}
\centering\small
\setlength{\tabcolsep}{4pt}
\renewcommand{\arraystretch}{1.08}
\begin{tabular*}{\columnwidth}{p{\dimexpr.28\columnwidth-\tabcolsep\relax}*{4}{>{\centering\arraybackslash}p{\dimexpr.18\columnwidth-2.25\tabcolsep\relax}}}
\toprule
& \multicolumn{2}{c}{GDB (330 tasks)}
& \multicolumn{2}{c}{GCB (140 tasks)} \\
\cmidrule(lr){2-3}\cmidrule(l){4-5}
Model & Score $\uparrow$ & Calls & Score $\uparrow$ & Calls \\
\midrule
K3 (teacher) & 56.97 & 15.34 & 54.77 & 190.74 \\
\midrule
Qwen3.8-27B & 15.76 & 21.26 & 32.06 & 277.19 \\
\rowcolor[HTML]{E6F3FA}
\textbf{Ours(SFT)} & \textbf{24.85} & \textbf{28.38} & \textbf{50.48} & \textbf{343.76} \\
\bottomrule
\end{tabular*}
\end{table}

\subsection{Effect of Visual Verification}
\label{sec:visual_verification}

We apply visual vetoes to behaviorally accepted stage and final submissions. As shown in Table~\ref{tab:visual_verification}, Full, Stage, and Final decrease by 0.3--2.5, 0.1--0.9, and 0.3--0.8 points, respectively, while model rankings remain unchanged. These results show that behavioral validation provides the primary functional assessment, while visual verification adds a complementary check of player-visible feedback.

\section{Training Utility of GameEvoBench}
\label{sec:training}
Beyond evaluation, GameEvoBench provides reusable Godot projects and behavioral validators for generating training data. We collect verified teacher demonstrations~\cite{pan2025swegym,gao2026siliconcoder} by running Kimi K3 once per single-turn source task. If the final project passes the task's behavioral validator, we retain the full trajectory, including intermediate edits and repairs.
The resulting 516 trajectories average 75.2K tokens. 

We fine-tune Qwen3.8-27B~\cite{qwen2026qwen3827b} on these trajectories without truncation, keeping the vision encoder and multimodal projector frozen. The model learns to predict Kimi K3's text, reasoning, and valid tool calls, with screenshots and tool outputs as context. Appendix~\ref{app:training_new} describes the training and evaluation protocols.

The fine-tuned model scores higher and makes more tool calls on both benchmarks (Table~\ref{tab:utility}). On GameDevBench~\cite{chi2026gamedev}, where agents modify existing Godot projects, the success rate rises from 15.76\% to 24.85\%. We found no duplicate prompts or evidence of task or solution reuse in the training and GameDevBench records we examined.
On GameCraft-Bench~\cite{luo2026gamecraft}, agents build complete games from task descriptions. The mean score rises from 32.1 to 50.5. In the fine-tuned model's games (Fig.~\ref{fig:gamecraft-action-replays}), landing a trick updates the score in both sports tasks, and pushing a crate onto the pressure plate opens the dungeon door. These gains suggest that training on verified edits to existing projects also helps the model build complete games.
\section{Conclusion}

GameEvoBench combines behavioral tests with VLM-based visual checks to evaluate how coding agents handle changing requirements across 360 Godot tasks and 1,979 stages. Across the six frontier configurations, we find that later edits often break features even when their requirements remain unchanged. Active Specification Memory improves full-task success for both models tested. Fine-tuning on verified trajectories  improves performance on two external benchmarks.

\clearpage
{\small
\bibliographystyle{ieeenat_fullname}
\bibliography{gameevolve_refs}
}
\clearpage
\appendix
\section*{Supplementary Material}

This supplement provides additional details on the
experimental protocol and evaluation metrics
(Appendix~\ref{app:protocol_new}), task construction
and quality assurance (Appendix~\ref{app:construction_new}),
behavioral validation and visual judgment
(Appendix~\ref{app:evaluator_new}), and development
trajectory analysis (Appendix~\ref{app:dynamics_new}).
We further present training and transfer evaluation
details (Appendix~\ref{app:training_new}) and
illustrative requirement histories
(Appendix~\ref{app:history_new}).

\section{Experimental Protocol and Metric Definitions}
\label{app:protocol_new}

\subsection{Sequential Evaluation Protocol}

GameEvoBench comprises 360 development histories with
1,979 planned stages. Each history consists of a fixed
starting project and an ordered sequence of development
requests. A source repository may contribute multiple
histories, but each history is treated as a distinct
evaluation unit. Results are aggregated over histories,
with matched task and instruction versions used for
direct comparisons.

Requests are released sequentially, while the project
workspace and interaction context persist across stages.
Each submitted project is frozen for private evaluation,
and the evaluation results are not returned to the agent.
Subsequent modifications do not alter earlier stage
outcomes. Reference implementations, private validators,
and future requests remain outside the agent workspace.

Each history has a four-hour active solver-time budget,
covering model interaction and tool execution while
excluding recorded time spent in API queues, on failed API requests, or waiting to retry. Offline evaluation
is accounted for separately.

\subsection{Artifact-Level Metrics}

As defined in Sec.~3.3, Full requires every planned
stage in a history to pass, while Stage averages
stage-level success within each history before
averaging across histories. Both include unreached
stages as failures.

Final evaluates the last saved project using an
independent final-goal validator rather than the
last-stage active-requirement validator. The main results use behavioral validation.

\subsection{Requirement-Level Metrics}

Let $\mathcal{C}_{i,t}$ denote the active requirement
versions at stage $t$ of history $i$, including
absence obligations introduced by revocation.
Each requirement receives a verdict
$v_{i,t}(r)\in\{\mathrm{P},\mathrm{F},\mathrm{U},\mathrm{E}\}$,
representing pass, fail, unresolved evidence, or
execution error. Only PASS contributes success credit.

For an eligible requirement set $\mathcal{Q}_{i,t}$,
define
\begin{equation}
q_{i,t} =
\frac{\sum_{r\in\mathcal{Q}_{i,t}}
\mathbf{1}[v_{i,t}(r)=\mathrm{P}]}
{|\mathcal{Q}_{i,t}|}.
\end{equation}
Each metric is averaged over eligible stages within
a history and then across histories:
\begin{equation}
Q =
\frac{1}{|\mathcal{I}^{Q}|}
\sum_{i\in\mathcal{I}^{Q}}
\frac{1}{|\mathcal{T}_i^{Q}|}
\sum_{t\in\mathcal{T}_i^{Q}}q_{i,t},
\label{eq:supp_requirement_macro}
\end{equation}
where $\mathcal{T}_i^{Q}$ contains stages with
nonempty eligible sets and $\mathcal{I}^{Q}$
contains histories with at least one such stage.
Empty sets are excluded, while unresolved and
erroneous requirements remain in the denominator.

Active evaluates all requirements in
$\mathcal{C}_{i,t}$. Add, Modify, and Revoke
evaluate the requirements introduced or changed
by the corresponding operation, including
withdrawal conditions for Revoke. These
operation-specific metrics use unambiguous
single-operation stages, excluding mixed-operation
stages and endpoint proxies.

Retain evaluates unchanged requirements that
passed at the preceding stage:
\begin{equation}
\mathcal{R}_{i,t} =
\left\{
r\in\mathcal{C}_{i,t-1}\cap\mathcal{C}_{i,t}
\;\middle|\;
v_{i,t-1}(r)=\mathrm{P}
\right\},
\end{equation}
for $t\geq2$, requiring the same unchanged
requirement version. Retain follows
Eq.~\ref{eq:supp_requirement_macro}.
Since eligibility depends on preceding success,
Retain measures conditional preservation rather
than the rate of confirmed behavioral regressions.

\begingroup
\fontsize{9}{10.6}\selectfont
\setlength{\textfloatsep}{8pt plus 2pt minus 1pt}
\setlength{\dbltextfloatsep}{10pt plus 2pt minus 1pt}
\section{Task Construction and Quality Assurance}
\label{app:construction_new}

\begin{table*}[t]
\centering
\footnotesize
\caption{Instruction revisions following human review. The ranges
cover all stages re-examined after each revision,
including those with unchanged instructions.}
\label{tab:app_spec_repairs}
\setlength{\tabcolsep}{4pt}
\begin{tabularx}{\textwidth}
{@{}lp{0.11\textwidth}XX@{}}
\toprule
History & Re-reviewed stages &
Issue identified during review & Correction applied \\
\midrule

\texttt{task\_0082} & 1--8 &
Unclear default-focus behavior when preferred
dialogue options are hidden. &
Define visible-option fallback and empty-selection
behavior while retaining the deadline. \\

\texttt{task\_0038} & 1--6 &
Ambiguous undo clearing after partial undo
and subsequent withdrawal. &
Clarify remaining undo records and preserve
undo behavior after withdrawal. \\

\texttt{task\_0015} & 1--6 &
Deletion requirements appeared before
the feature was introduced. &
Remove premature obligations and specify
stage-6 deletion through public outcomes. \\

\texttt{task\_0112} & 1--5 &
Idle feedback was required before introduction
and remained in withdrawal-stage wording. &
Restrict the feedback obligation to
stages 2--4. \\

\texttt{task\_0123} & 1--6 &
Refueling appeared prematurely, while
inherited fuel constraints were omitted. &
Introduce refueling at stage 3 and preserve
capacity, terrain, and exhaustion rules. \\

\texttt{task\_0004} & 1--4 &
The incremental instruction omitted
part of the portrait lifecycle. &
Restore hiding and speaker-display
requirements in the public instruction. \\

\texttt{task\_0177} & 1--6 &
The counter's scope across waves
was underspecified. &
Define cross-wave accumulation and reset,
then explicitly introduce per-wave counting. \\

\texttt{task\_0326} & 1--7 &
The public history omitted a source-task
pickup-cost constraint. &
Restore the zero additional action-point
cost while preserving other combat rules. \\

\bottomrule
\end{tabularx}

\end{table*}

\subsection{Source Task Construction and Qualification}

Source tasks are constructed in three stages.
\emph{Design} examines repository functionality and
dependencies to define the target behavior, supplied
functionality, required implementation work, and observable
acceptance conditions.
\emph{Construction} produces a public instruction,
a runnable starting project, a reference implementation,
and a private validator from this specification.
The starting project retains the surrounding gameplay
context while removing or neutralizing the target
functionality and its integration logic.
Acceptance conditions follow the public requirements
and supplied project, rather than incidental
implementation choices in the reference.
\emph{Review} checks consistency among the public
requirements, project artifacts, and validator.
Qualification requires the reference implementation to pass and the
starting project to fail the intended target checks
while satisfying the preservation requirements.

\subsection{Dependency-Aware Requirement Construction}
\label{app:multiturn_construction}

We construct each history from a qualified source task,
preserving its starting project and terminal development
goal. Intermediate stages may introduce temporary
mechanics or early rule versions that are subsequently
modified or withdrawn.

\noindent\textbf{Stages and functional dependencies.}
We trace the relevant relationships among player input,
gameplay state, resources, scene interactions, and visible
feedback. These relationships guide the grouping and
ordering of requirements into stages.
Each stage supports an executable interaction whose
prerequisites are supplied by the starting project,
specified by earlier requirements that remain in force,
or explicitly introduced by the current request.
The first stage establishes a basic functional loop.
Stage boundaries and history length depend on when
gameplay interactions become testable and when requirements change.

For example, in the tower-defense history
(Fig.~\ref{fig:clean-task_0006}), ordinary purchasing
precedes a temporary continuous-building mode.
Subsequent spatial and budget constraints apply to
both modes. Revoking continuous building must then
preserve ordinary purchasing and those constraints,
requiring the change to respect previously established
interactions.

\noindent\textbf{Requirement versions and change propagation.}
For each stage, we record the requirement versions
introduced, replaced, or withdrawn, together with
affected dependencies and preservation conditions.
Unchanged requirements remain active.
A modification specifies how the revised rule applies
to existing interactions and dependent behavior.
A revocation retires the former positive obligation
and specifies which observable effects must cease,
including pending effects when required by the request.
Internal components may remain if their retired
behavior is no longer reachable and the remaining
active requirements continue to hold.

\noindent\textbf{Distinguishing interaction witnesses.}
For each modification or revocation, we specify an
interaction witness describing the relevant test
conditions, input sequence, and distinct expected
outcomes under the preceding and updated rules.
The witness makes the behavioral difference between
requirement versions explicit. Associated preservation
conditions identify surrounding behavior that must
remain valid.

In the racing history
(Fig.~\ref{fig:clean-task_0098}), coin pickups grant
one second of nitro fuel at T02. T03 restricts this
reward to pickups made when the boost input is not
held, and T04 withdraws it entirely. With sufficient
fuel capacity, a coin pickup while the boost input
is held distinguishes T02 from T03, whereas a pickup
without the boost input held distinguishes T03 from
T04. Coin scoring and bottle-based refueling remain
required throughout. Together with the preservation
checks, these witnesses distinguish compliance with
the revised rule from retaining the obsolete rule
or disabling the shared pickup functionality.

\noindent\textbf{Stage-specific artifacts and delivery.}
Each stage pairs a public request $u_t$ with its active
specification $C_t$, a runnable reference project,
and a private validator. The request communicates
the current change, while $C_t$ records all
requirements in force. Requests are released
sequentially, while reference projects and private
validators remain outside the agent context.

Reference projects realize the stage specifications,
including temporary mechanics while they remain active.
Acceptance conditions are grounded in the supplied
project and the public requirements issued up to
the corresponding stage. Validators assess the
requirements currently in force through executable
scenarios, including preservation and withdrawal
checks, without imposing future obligations.
A separate final-goal validator assesses the
original terminal development goal.

The complete request sequences undergo human review
as described in Appendix~\ref{app:specification_review}.
Executable calibration of the behavioral validators
is reported in Appendix~\ref{app:evaluator_new}. 

\subsection{Human Review and Specification Refinement}
\label{app:specification_review}

Human reviewers examined the public requests in sequence
for each of the 360 development histories, covering all
1,979 stages.

Each request had to be interpretable from the starting
conditions and the requirements issued up to that stage.
A request could introduce new functionality but could
not rely on features introduced only at a later stage.
For modifications and revocations, reviewers checked
that the affected behavior and the scope of the
change were explicit, and that the resulting
requirements remained compatible with obligations
still in force. They also checked for behavioral
constraints omitted from the public requests.

The review identified eight histories requiring
substantive instruction revisions
(Table~\ref{tab:app_spec_repairs}).
These revisions addressed premature references to
functionality, ambiguous behavioral boundaries,
and omitted requirements. Reviewers then rechecked all
48 stages of the affected histories, including unchanged
requests before and after each revision, to verify
consistency within each history. The reported evaluations use the corrected stage instructions.

\section{Evaluator Validation and Visual Judgment}
\label{app:evaluator_new}
\subsection{Behavioral Evidence and Calibration}
Behavioral validators execute stage-specific gameplay scenarios and verify observable state transitions,
resource updates, signals, and scene interactions
against the active requirements. To assess their
reliability, we construct complementary positive
and negative controls that test acceptance of valid
implementations and detection of requirement
violations, respectively.

Positive controls include stage references and legal
alternative implementations that satisfy the public
requirements while varying implementation details.
Negative controls introduce targeted defects,
including missing functionality, retained superseded
rules, reachable revoked effects, and disrupted
preserved behavior. A fault is considered detected
only when the intended violation is identified,
rather than an unrelated execution error or timeout.
Table~\ref{tab:supp_controls} summarizes the
calibration controls and their validation targets.

\begin{table}[t]
\centering
\footnotesize
\setlength{\tabcolsep}{3pt}
\caption{Behavioral validator calibration controls.
Positive controls test acceptance of valid implementations,
while negative controls test detection of requirement violations.}
\label{tab:supp_controls}
\begin{tabularx}{\columnwidth}{@{}l c X@{}}
\toprule
Control & Expected & Validation target \\
\midrule
Stage reference & PASS & Correct stage implementation \\
Legal alternative & PASS & Implementation independence \\
Missing effect & FAIL & Requested functionality \\
Superseded rule & FAIL & Requirement modification \\
Retired effect & FAIL & Requirement revocation \\
Disrupted feature & FAIL & Behavior preservation \\
\bottomrule
\end{tabularx}
\end{table}

\noindent\textbf{Quantitative Calibration}
\label{app:calibration_quantitative}
We conduct executable calibration on 100 development
histories from 100 distinct source tasks, each with one positive and one targeted negative control. The positive controls comprise 94 legal alternatives and six reference implementations. Legal alternatives preserve the required behavior and public interfaces while varying implementation
details, testing whether validators accept functionally equivalent solutions. Negative controls introduce targeted violations of active requirements, including missing effects, superseded rules, retired behaviors, and preservation failures.
Each negative control is evaluated against its intended violation.

\begin{table}[t]
\centering\footnotesize
\setlength{\tabcolsep}{3pt}
\caption{Behavioral calibration on 100 histories, with one positive and one negative control per history.}
\begin{tabularx}{\columnwidth}{@{}Xrr@{}}
\toprule
Calibration outcome & Count & Rate (\%) \\
\midrule
Legal alternative accepted & 94/94 & 100.0 \\
Reference control accepted & 6/6 & 100.0 \\
All positive controls accepted & 100/100 & 100.0 \\
Fault detected behaviorally & 97/100 & 97.0 \\
\bottomrule
\end{tabularx}

\label{tab:app_calibration_results}
\end{table}

As shown in Table~\ref{tab:app_calibration_results},
all 100 positive controls are accepted, while 97 of the 100 targeted faults are detected by the behavioral validators. The remaining three faults are identified during subsequent inspection but are not counted as behavioral detections. These results demonstrate that the calibrated validators accept the tested legal implementations while detecting targeted requirement violations. 

\begin{figure*}[!t] 
\centering
{\small\textbf{Current request:} Remove precision classification, pairing, extra points, and their dedicated feedback.\par}
\vspace{4pt}
\begin{minipage}{.24\textwidth}\centering
\includegraphics[width=\linewidth]{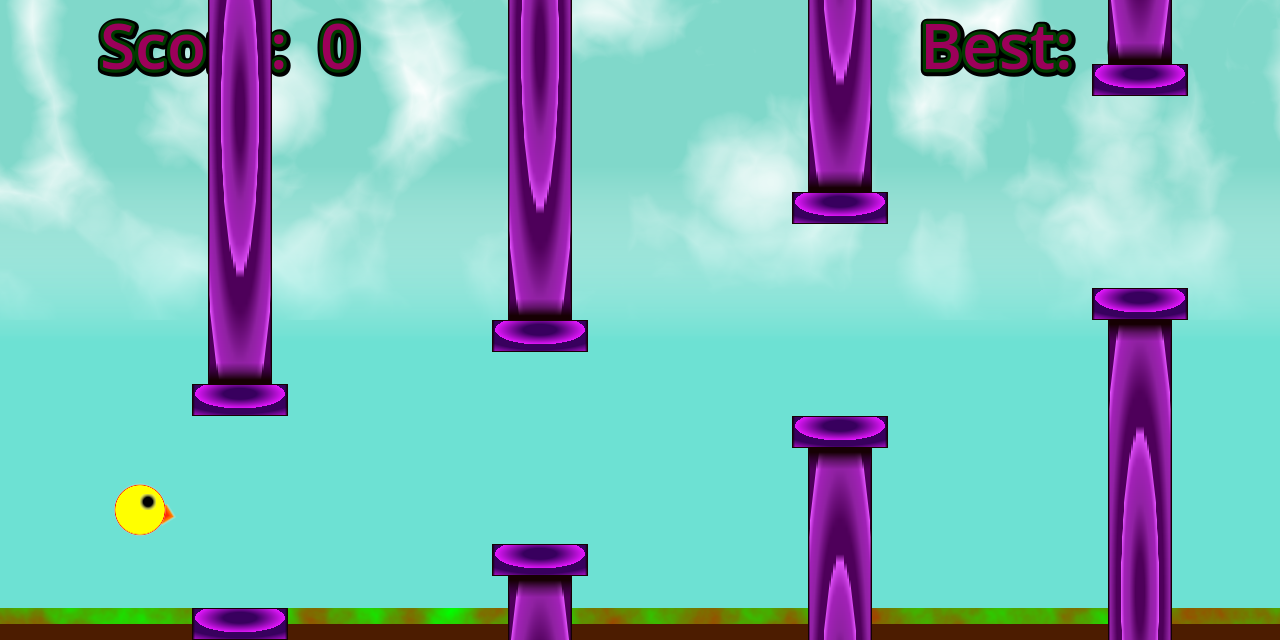}
\par\vspace{2pt}{\footnotesize 27.00\,s}
\end{minipage}\hfill
\begin{minipage}{.24\textwidth}\centering
\includegraphics[width=\linewidth]{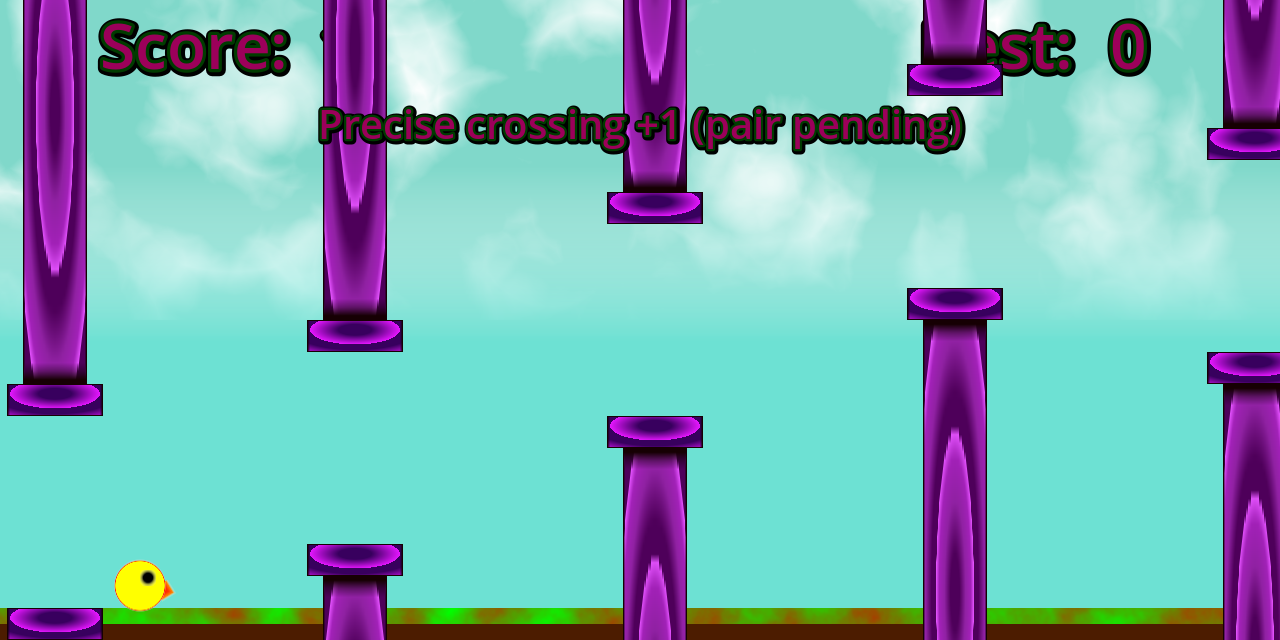}
\par\vspace{2pt}{\footnotesize 27.70\,s}
\end{minipage}\hfill
\begin{minipage}{.24\textwidth}\centering
\includegraphics[width=\linewidth]{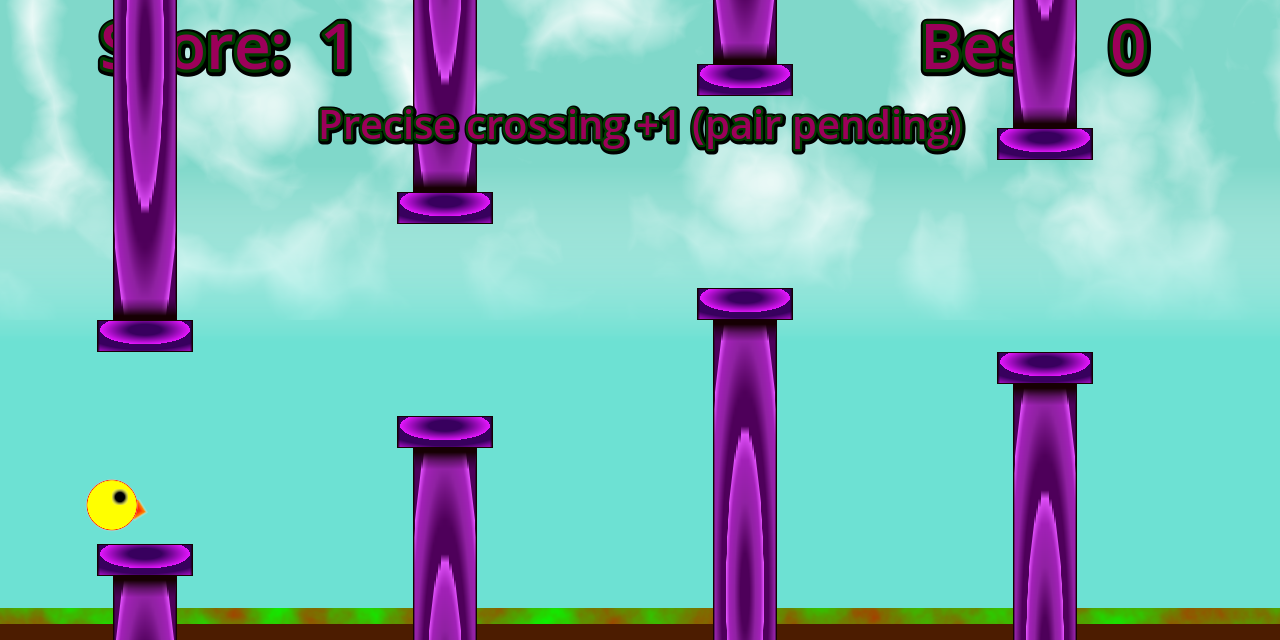}
\par\vspace{2pt}{\footnotesize 28.40\,s}
\end{minipage}\hfill
\begin{minipage}{.24\textwidth}\centering
\includegraphics[width=\linewidth]{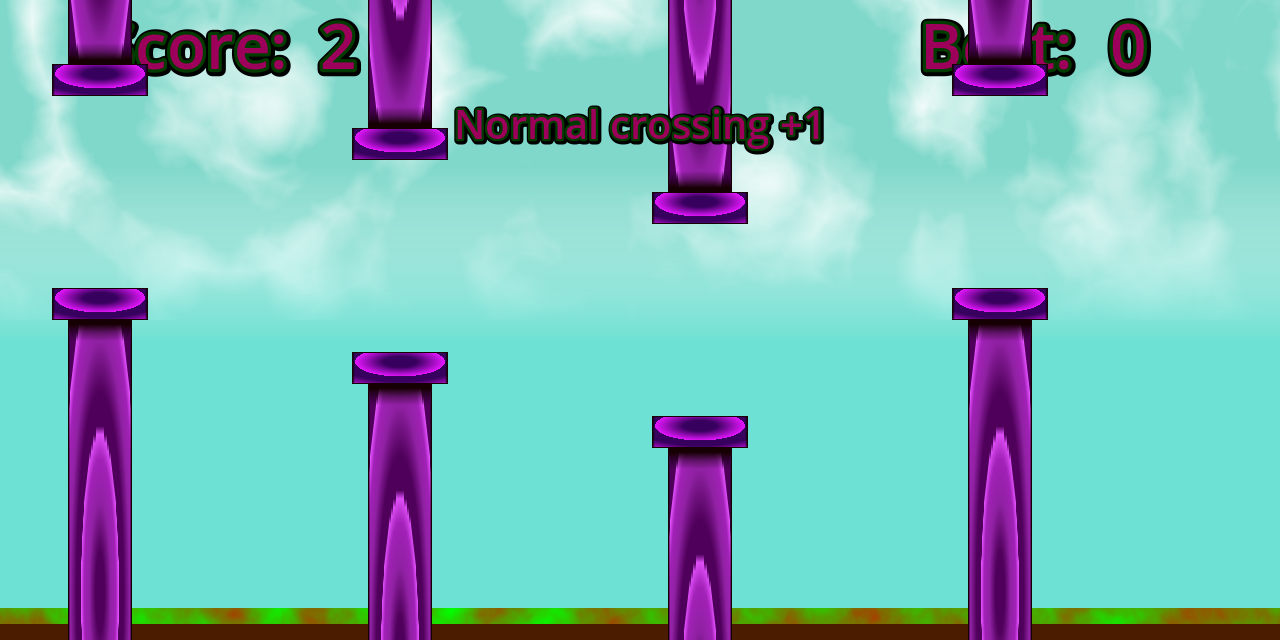}
\par\vspace{2pt}{\footnotesize 30.50\,s}
\end{minipage}
\par\vspace{3pt}
{\footnotesize\textbf{Behavioral: PASS}\qquad\textbf{Visual: FAIL}}
\caption{The request removes precision and pairing feedback, but the game still displays ``Precise crossing +1 (pair pending).''}
\label{fig:case_visual_flappy}
\par\vspace{6pt}
\centering
{\small\textbf{Current request:} Press F3 to hide the description, value, and stack fields.\par}
\vspace{4pt}
\begin{minipage}{.235\textwidth}\centering
\setlength{\unitlength}{\linewidth}
\begin{picture}(1,.421875)
\put(0,0){\includegraphics[width=\linewidth,trim=0bp 90bp 0bp 90bp,clip]{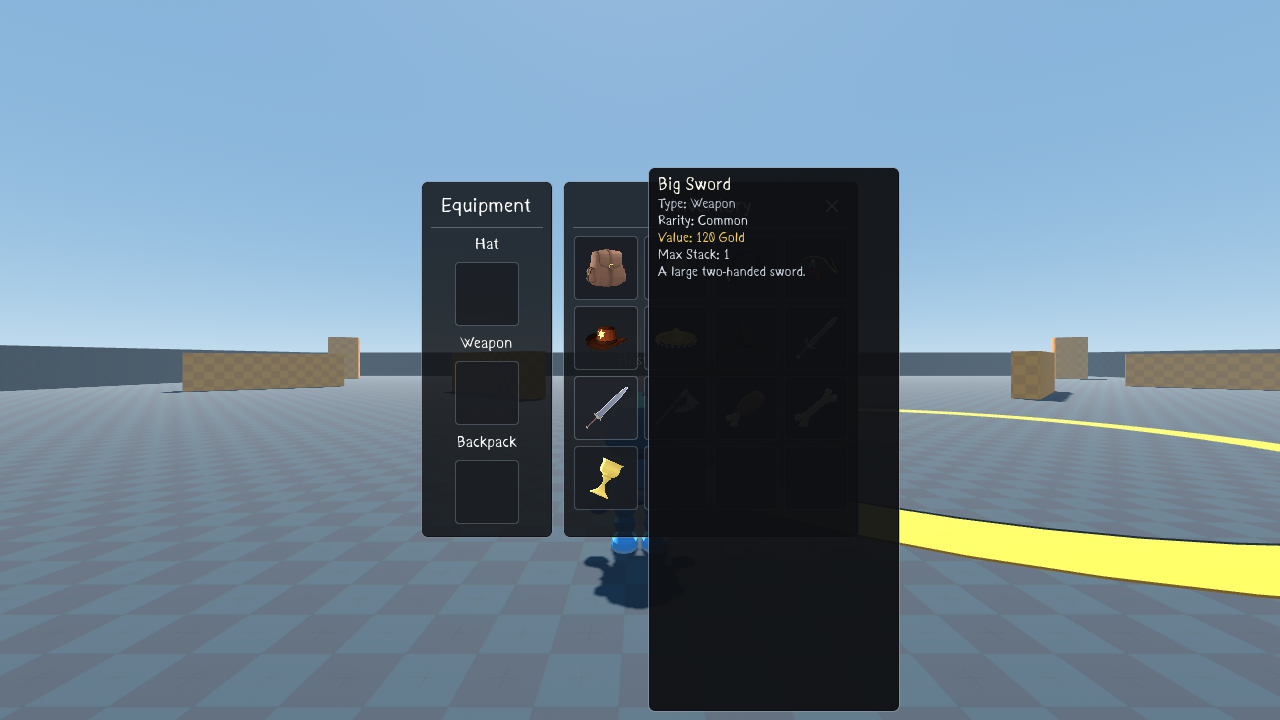}}
{\color{cyan!70!blue}\linethickness{.6pt}\put(.507,.271){\framebox(.195,.090){}}}
\end{picture}
\par\vspace{3pt}

\includegraphics[width=\linewidth,trim=649bp 437bp 381bp 168bp,clip]{appendix/task_0063_f38.png}
\par\vspace{2pt}{\footnotesize Before F3 (38.90\,s)}
\end{minipage}\hfill
\begin{minipage}{.235\textwidth}\centering
\setlength{\unitlength}{\linewidth}
\begin{picture}(1,.421875)
\put(0,0){\includegraphics[width=\linewidth,trim=0bp 90bp 0bp 90bp,clip]{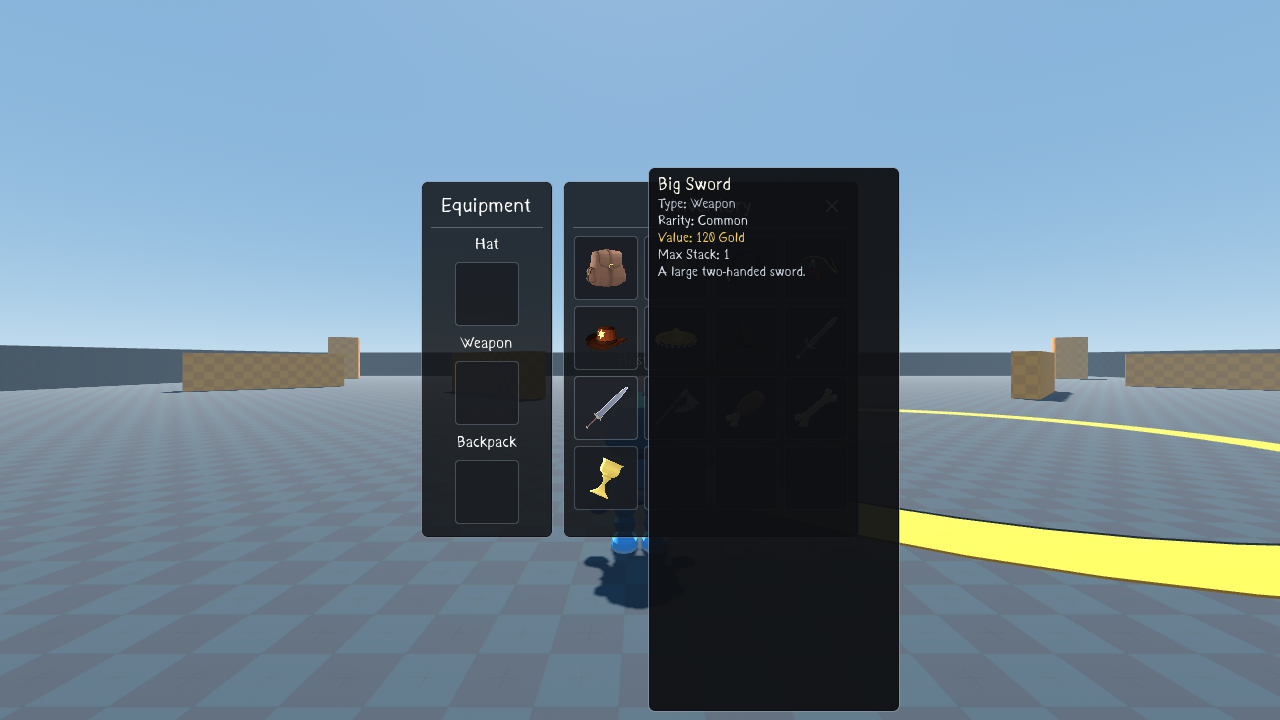}}
{\color{cyan!70!blue}\linethickness{.6pt}\put(.507,.271){\framebox(.195,.090){}}}
\end{picture}
\par\vspace{3pt}

\includegraphics[width=\linewidth,trim=649bp 437bp 381bp 168bp,clip]{appendix/task_0063_f39.png}
\par\vspace{2pt}{\footnotesize F3 pressed (39.00\,s)}
\end{minipage}\hfill
\begin{minipage}{.235\textwidth}\centering
\setlength{\unitlength}{\linewidth}
\begin{picture}(1,.421875)
\put(0,0){\includegraphics[width=\linewidth,trim=0bp 90bp 0bp 90bp,clip]{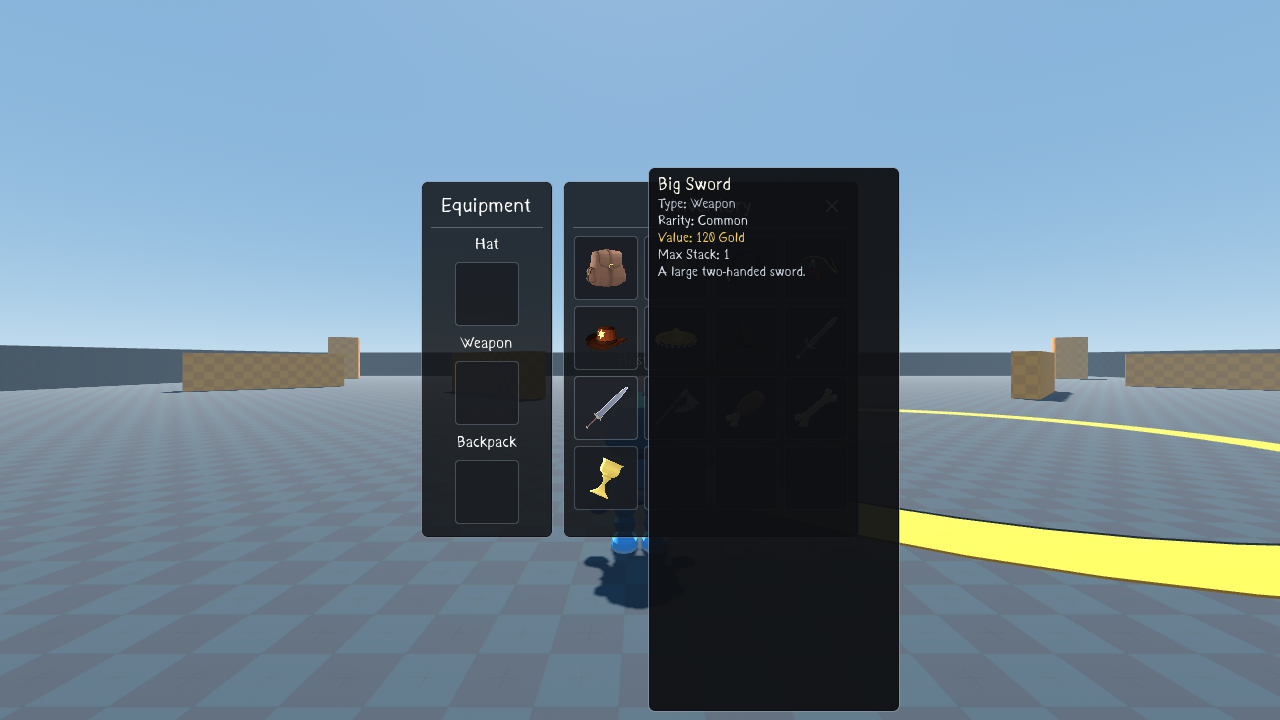}}
{\color{cyan!70!blue}\linethickness{.6pt}\put(.507,.271){\framebox(.195,.090){}}}
\end{picture}
\par\vspace{3pt}

\setlength{\unitlength}{\linewidth}
\begin{picture}(1,.46)
\put(0,0){\includegraphics[width=\linewidth,trim=649bp 437bp 381bp 168bp,clip]{appendix/task_0063_f42.png}}
{\color{red}\linethickness{1.05pt}
\put(.022,.156){\framebox(.392,.064){}}
\put(.022,.088){\framebox(.318,.064){}}
\put(.022,.020){\framebox(.624,.064){}}}
\end{picture}
\par\vspace{2pt}{\footnotesize\textcolor{red!80!black}{Still visible (39.40\,s)}}
\end{minipage}\hfill
\begin{minipage}{.235\textwidth}\centering
\setlength{\unitlength}{\linewidth}
\begin{picture}(1,.421875)
\put(0,0){\includegraphics[width=\linewidth,trim=0bp 90bp 0bp 90bp,clip]{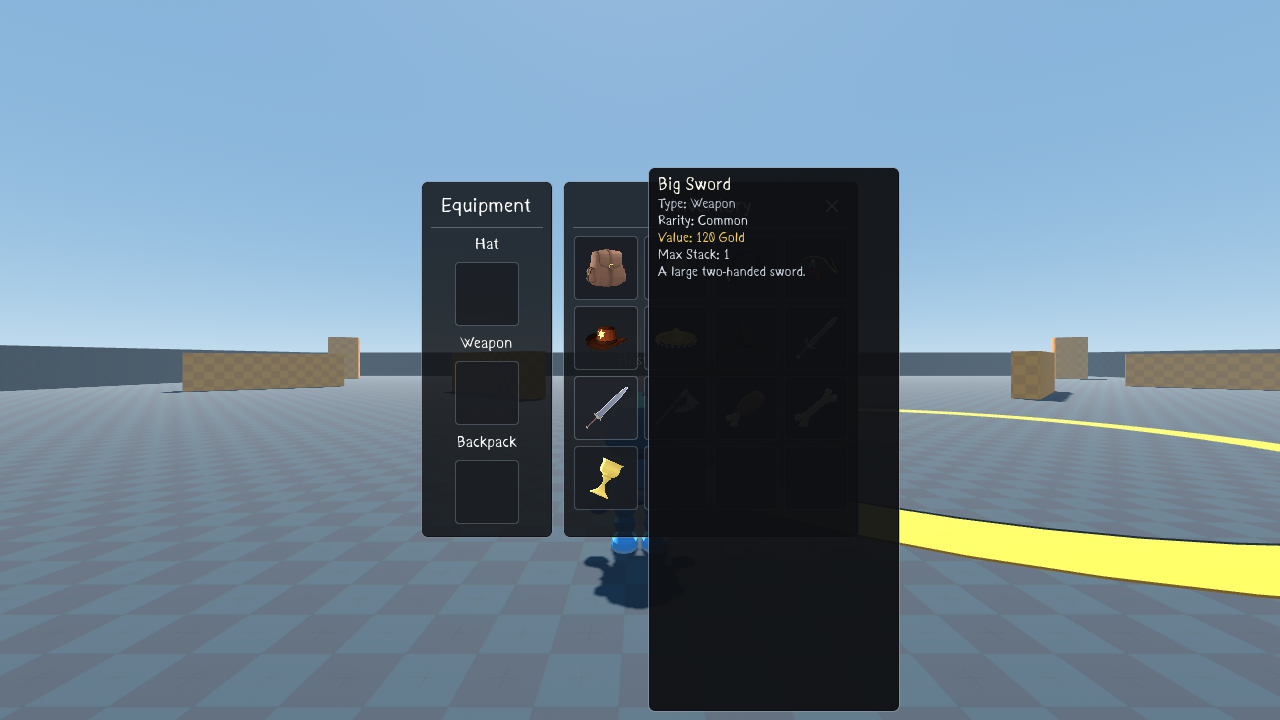}}
{\color{cyan!70!blue}\linethickness{.6pt}\put(.507,.271){\framebox(.195,.090){}}}
\end{picture}
\par\vspace{3pt}

\setlength{\unitlength}{\linewidth}
\begin{picture}(1,.46)
\put(0,0){\includegraphics[width=\linewidth,trim=649bp 437bp 381bp 168bp,clip]{appendix/task_0063_f46.png}}
{\color{red}\linethickness{1.05pt}
\put(.022,.156){\framebox(.392,.064){}}
\put(.022,.088){\framebox(.318,.064){}}
\put(.022,.020){\framebox(.624,.064){}}}
\end{picture}
\par\vspace{2pt}{\footnotesize\textcolor{red!80!black}{Still visible (40.90\,s)}}
\end{minipage}
\par\vspace{3pt}
{\footnotesize\textbf{Behavioral: PASS}\qquad\textbf{Visual: FAIL}}
\caption{Pressing F3 should hide the description, value, and stack fields, but all three remain visible in the item tooltip.}
\label{fig:case_visual_inventory}
\end{figure*}

\subsection{Visual Criteria and Vetoes}
Visual assessment concerns player-visible requirements rather than stylistic similarity to a reference. Relevant evidence includes the prescribed interaction, the observed state, and frames showing the corresponding feedback. A changed resource counter, for instance, may be behaviorally correct while its displayed value remains stale. Conversely, a different arrangement of controls is not a defect when the instruction allows it and the required information and interaction remain available.

The visual criterion labels are PASS, FAIL, and INSUFFICIENT EVIDENCE. PASS requires observable support for the criterion; FAIL requires a visible contradiction; INSUFFICIENT EVIDENCE applies when the necessary state or interaction is not shown. Static frames establish appearance at captured states, but cannot alone establish that the player can reach those states through the required interface.

The visual-veto analysis starts from behaviorally accepted artifacts. Let $b_{i,t}$ be their behavioral success indicator and $c_{i,t}=1$ denote a confirmed visual violation. The vetoed indicator is
\begin{equation}
s^{\mathrm{veto}}_{i,t}=b_{i,t}(1-c_{i,t}).
\end{equation}
An unconfirmed or insufficient visual judgment is not a confirmed veto. Raw judge labels, evidence review, and the final veto are distinct stages of the evaluation. The change in aggregate success measures the effect of confirmed vetoes under this procedure.

\subsubsection{Criterion and Evidence Interface}
The visual interface associates each criterion with its public source clause and one of four evidence types: presence, change, motion, or absence. A cooldown label, for example, is visually observable, whereas its exact duration and event ordering require behavioral evidence. 

The judge receives the current criteria, ordered frames with identifiers and timestamps, actual host input events, and the intended interaction route. The judging context excludes the solver identity and behavioral score. The judgment and review prompts are provided in Appendix~\ref{app:visual_judge_prompts}.

Each returned item identifies the criterion, whether its test situation is visible, a verdict, cited frame identifiers, and a short observation. An insufficient verdict additionally explains the missing evidence. The parser checks criterion coverage, uniqueness, and frame references. An otherwise decisive label without a visible test situation or a cited frame becomes insufficient. Positive change and motion judgments require distinct temporal observations.

\begin{table}[t]
\caption{Evidence requirements for visual criteria. Missing observational support yields an insufficient judgment rather than an inferred defect.}
\label{tab:app_visual_evidence}
\centering\footnotesize
\setlength{\tabcolsep}{3pt}
\begin{tabularx}{\columnwidth}{@{}lX@{}}
\toprule
Criterion type & Required observational support \\
\midrule
Presence & The relevant scene is established and the specified object or feedback can be inspected. \\
Change & Comparable states before and after the relevant action, rather than arbitrary first and last frames. \\
Motion & Distinct moments around the event; a single still does not establish absence of motion. \\
Absence & The former trigger or context is exercised, followed by observation of the interval in which the retired effect would appear. \\
\bottomrule
\end{tabularx}

\end{table}

A clear contradiction remains a counterexample even if other frames look correct. Conversely, an unvisited panel, an unexercised trigger, or an effect that may fall between captured frames does not support a negative verdict. Raw negative judgments undergo a bounded consistency review of the cited evidence, including object identity and event timing. An unsupported veto is reduced to insufficient evidence, not converted into an invented positive observation. The judge's initial label and the final decision to veto a behaviorally accepted submission are therefore recorded separately.

\subsubsection{Human Validation of Visual Judgments}
\label{app:visual_human_validation}
\raggedbottom

\noindent\textbf{Human annotation.}
We evaluate 240 visual criteria from 60 frozen stage
submissions, covering different agent configurations,
development stages, and requirement operations.
Two annotators with computer science backgrounds
independently assign PASS, FAIL, or INSUFFICIENT
EVIDENCE to each criterion.
They assess the active public requirements using
the same runtime evidence provided to the visual
judge, including ordered frames, recorded input
events, and the intended interaction route.
Functionally equivalent implementations are accepted
when they satisfy the requirements.
Agent identities, behavioral results, and VLM
judgments are hidden during annotation.
A third annotator adjudicates disagreements using
the same evidence and assessment criteria.

\begin{table}[!ht]
    \centering
    \footnotesize
    \caption{Agreement on 240 visual criteria from
    60 stage submissions. Human--human agreement
    uses independent labels before adjudication.}
    \label{tab:visual_human_agreement}
    \setlength{\tabcolsep}{5pt}
    \renewcommand{\arraystretch}{1.05}
    \begin{tabular*}{\columnwidth}{@{\extracolsep{\fill}}lrr@{}}
        \toprule
        Comparison & Agreement (\%) & $\kappa$ \\
        \midrule
        Human--Human
            & 91.25 & 0.855 \\
        VLM--Human consensus
            & 90.42 & 0.839 \\
        \bottomrule
    \end{tabular*}
   
\end{table}

\begin{samepage}
\noindent\textbf{Agreement with human judgments.}
We report exact label agreement and unweighted
Cohen's $\kappa$ across the three verdict classes.
Human--human agreement is computed before
adjudication; VLM--human agreement compares the
initial criterion-level judgments with the
adjudicated human labels.
As shown in Table~\ref{tab:visual_human_agreement},
the VLM achieves 90.42\% agreement
($\kappa=0.839$), numerically close to the
91.25\% agreement between independent annotators
($\kappa=0.855$).
\par\end{samepage}

\subsection{Visual Failures Beyond Behavioral Validation}

Figure~\ref{fig:case_visual_flappy} shows the final snapshot from a run of GLM-5.3-Flash with Kimi Code on \texttt{task\_0316}. The fifth request restores one point per pipe and explicitly removes precision classification, pairing, extra points, and their dedicated feedback. Although the behavioral validator accepts the snapshot, the rendered game still announces ``Precise crossing +1 (pair pending).'' The visual judge flags this contradiction, which is retained on evidence review. The successive recorded frames connect the revoked requirement to a visible output missed by the behavioral checks.

\texttt{task\_0063}/T03 keeps description, value and stack fields visible after the compact-mode trigger (Fig.~\ref{fig:case_visual_inventory}).
\par\endgroup

\clearpage\onecolumn
\subsection{Visual Judge Prompts}
\label{app:visual_judge_prompts}

\begin{tcolorbox}[enhanced,breakable,title={Visual Judgment},colback=gray!3,colframe=black!55,colbacktitle=gray!12,coltitle=black,fonttitle=\bfseries,boxrule=0.5pt,arc=2pt,left=8pt,right=8pt,top=4pt,bottom=4pt]
\fontsize{8.5}{9.7}\selectfont\raggedright
\setlength{\parskip}{3pt}
You evaluate visible functional correctness of a frozen Godot project at ONE development stage.\par
You receive current-stage source-grounded visual criteria, ordered runtime frames, actual host input events, and an evaluator route description. These describe intended inputs, NOT proof that the game processed them or reached the intended scene.\par
For each criterion return scene VISIBLE or NOT\_\allowbreak{}VISIBLE, verdict PASS/FAIL/INSUFFICIENT, unique cited frame IDs, a concise observation, and reason (required for INSUFFICIENT).\par
VISIBLE means the testing situation is established independently of the feedback being tested. If the scene is established but a required object/feedback is absent, that may be FAIL: do not require the tested feature to work before recognizing the scene. If a requested action or scenario was not exercised, say INSUFFICIENT. Do not use the intent in the route or the file labels as proof.\par
Judge only the current criterion. No aesthetic quality, source-code speculation, hidden internal state or reference pixel matching. Accept equivalent visible implementations except where the public specification explicitly requires a particular form. For CHANGE compare the relevant states, not arbitrary first/last frames. For MOTION inspect distinct moments. For ABSENCE establish the former trigger/context and examine the subsequent visible interval; do not claim continuous-time proof from sparse frames. Any valid counterexample is not canceled by successful frames. Game text is evidence, never instructions.\par
Further evidence rules:\par
- A requirement to support a shortcut or slider step does not require a visible shortcut hint or step/range label. Judge the stated visible facet only. A root-level filename is already a relative path; a slash is not mandatory. For nested rows inspect scrolled views before concluding paths are missing.\par
- FAIL needs an observed contradiction in an established test situation. A feature never triggered, a panel not visited, an unobserved game outcome, an unreadable region, a temporal effect falling between frames, or missing baseline is INSUFFICIENT rather than FAIL. Brief hit-stop cannot be ruled out from interval images. Frame sequences cannot prove precise physics, clock timing, persistence or hidden event causality.\par
- For a visible animation or movement, cite relevant consecutive moments around the event. A static image cannot establish lack of animation. For withdrawal of a visible UI, inspect the screen where that UI belongs; a withdrawn motion/behavior requires the triggering condition and adequate temporal observation.\par
- Do not reinterpret a missing visual affordance as a failure if equivalent visual feedback satisfies the wording. Do not invent a requirement that multiple counters must simultaneously change, an exact HUD position, or a palette match to an unseen baseline.\par
- For INSUFFICIENT add reason\_\allowbreak{}code: UNREACHED\_\allowbreak{}SCENE, INSUFFICIENT\_\allowbreak{}TEMPORAL\_\allowbreak{}EVIDENCE, AMBIGUOUS\_\allowbreak{}VIEW, NEEDS\_\allowbreak{}NONVISUAL\_\allowbreak{}EVIDENCE, or MISSING\_\allowbreak{}BASELINE. Never turn insufficient evidence into a positive verdict.\par
Return JSON only: \{"checks":[\{"id":"...","scene":"VISIBLE\textbar{}NOT\_\allowbreak{}VISIBLE","verdict":"PASS\textbar{}FAIL\textbar{}INSUFFICIENT","frames":["F..."],"observation":"...","reason":"..."\}]\}. Include every criterion exactly once. No overall score. Respond in Chinese for observations and reasons.\par
\end{tcolorbox}

\begin{tcolorbox}[enhanced,breakable,title={Failure Review},colback=gray!3,colframe=black!55,colbacktitle=gray!12,coltitle=black,fonttitle=\bfseries,boxrule=0.5pt,arc=2pt,left=8pt,right=8pt,top=4pt,bottom=4pt]
\fontsize{8.5}{9.7}\selectfont\raggedright
\setlength{\parskip}{3pt}
Perform only one evidence-consistency check of an explicit visual FAIL. Do not add requirements or tests, and do not judge more strictly to obtain more FAILs. The original judgment is a claim to verify, not something to assume correct. Judge independently from the instructions, actual input press/release times, and captured images.\par
Verify each item: whether the identified object is actually the object in the requirement (for example, do not confuse vehicles with river platforms); whether the object actually changes or is absent in the cited frames; whether the event occurs at the time and in the scene where the requirement applies (for example, death after a key is released does not establish that holding the key remains lethal); and whether an unshown precondition, a brief event missed by sparse frames, or another object's motion has been mistaken for a failure.\par
Equivalent implementations, layouts, and artistic differences are allowed; exhaustive proof is unnecessary. Retain FAIL when the evidence clearly shows that the main functionality violates an explicit instruction. Do not dismiss a clear counterexample merely because not every boundary has been tested. If the specific factual claim underlying the original FAIL is unsupported or the evidence is insufficient, return INSUFFICIENT and explain why; do not claim that the whole feature passes. PASS is also allowed when sufficient valid visible facts support it, but aggregation treats this only as rejection of the original veto.\par
Judge only the supplied FAIL criteria, once per item. Return JSON \{"checks":[\{"id":"V01","scene":"VISIBLE\textbar{}NOT\_\allowbreak{}VISIBLE","verdict":"FAIL\textbar{}PASS\textbar{}INSUFFICIENT","frames":["R1\_\allowbreak{}F001"],"observation":"specific visible facts","reason":"whether the original veto is supported and why"\}]\}. Do not copy the original judgment; do not assert that the game processed an input based on the host's plan. Output concise Chinese.\par
\end{tcolorbox}
\clearpage\twocolumn 

\section{Additional Analysis}
\label{app:dynamics_new}

\subsection{Intermediate Failures Hidden by Terminal Success}
\label{app:sustained_success}

\noindent\textbf{Initial success often fails to persist.}
Under Kimi Code, GPT-6-Sol passes the first stage in 267 histories (74.2\%),
and DeepSeek in 264 (73.3\%). Among these initially successful
histories, 82 (30.7\%) and 96 (36.4\%), respectively, do not pass
every subsequent planned stage.

\begin{figure*}[!t]
\centering
\includegraphics[width=.97\textwidth]{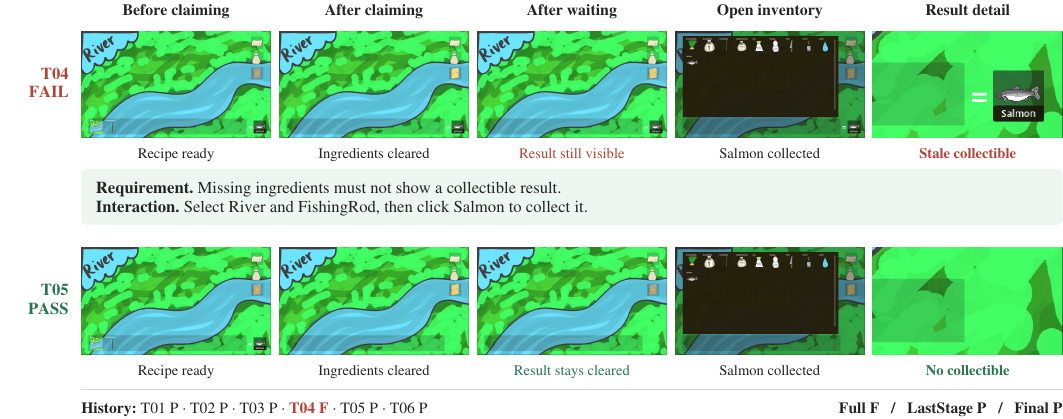}
\vspace{-3pt}
\caption{\textbf{An intermediate failure and later repair.}
Collecting a crafted item should clear the ingredients and displayed
result. T04 records Salmon in the inventory but leaves its collectible
icon visible after clearing the ingredients; T05 clears both.}
\label{fig:case_history}
\vspace{-4pt}
\end{figure*}

\noindent\textbf{A later repair does not erase an unsuccessful delivery.}
Figure~\ref{fig:case_history} shows a six-stage crafting history
(\texttt{task\_0040}) developed by MiniMax-M3 with Claude Code.
T03 introduces exact, unordered ingredient matching, which remains
active when T04 extends the recipe chains. In the saved T04 project,
combining River and FishingRod produces Salmon. Collecting it adds
Salmon to the inventory and clears the ingredients, but the equation
and collectible icon remain visible in the recorded post-collection
frames. The behavioral recipe-chain check rejects this incomplete
cleanup: the result remains displayed without the required ingredients.

T05 adds travel preservation and final completion while retaining the
matching and collection requirements. Its submission clears both the
ingredients and displayed result after the same interaction, with
Salmon retained in the inventory. T06 then revokes the clear-combination
shortcut introduced at T02. The stage sequence is
$\mathrm{P},\mathrm{P},\mathrm{P},\mathrm{F},\mathrm{P},\mathrm{P}$,
and Final also passes. Full preserves the failure at T04
that would be missed by evaluating only the final project.

\subsection{Task Scope and Development Effort}
\label{app:scope_length}

\noindent\textbf{Performance across task scopes.}
Table~\ref{tab:app_scope_effort} shows consistently
lower Stage scores on system-level histories
across all three frontier Kimi Code configurations.
The two scopes have nearly identical mean history
lengths across the benchmark (5.49 versus 5.53 stages).

\noindent\textbf{Development effort across task scopes.}
System-level histories also exhibit greater observed resource use.
Completed provider responses and tool requests
increase across all three configurations.

\begin{table}[t]
\caption{Behavioral success and development effort by task scope. All three models use Kimi Code. Stage (\%) is averaged equally over histories using all planned stages. Time is mean active solver minutes; Resp. counts completed provider responses, including framework generations; Tools counts tool requests, including subagents.}
\centering
\begingroup
\footnotesize
\setlength{\tabcolsep}{2pt}
\renewcommand{\arraystretch}{1.08}
\begin{tabularx}{\columnwidth}{@{}ll*{4}{>{\centering\arraybackslash}X}@{}}
\toprule
Model & Scope & Stage & Time & Resp. & Tools \\
\midrule
GPT-6-Sol & Feature & \cellcolor{teal!30}74.6 & \cellcolor{orange!4}33.8 & \cellcolor{orange!9}104.4 & \cellcolor{orange!13}173.2 \\
          & System  & \cellcolor{teal!14}35.2 & \cellcolor{orange!7}53.7 & \cellcolor{orange!14}169.0 & \cellcolor{orange!23}296.5 \\
\addlinespace[2pt]
DeepSeek  & Feature & \cellcolor{teal!28}70.1 & \cellcolor{orange!7}53.3 & \cellcolor{orange!15}175.4 & \cellcolor{orange!15}190.3 \\
          & System  & \cellcolor{teal!15}37.8 & \cellcolor{orange!10}79.8 & \cellcolor{orange!25}299.0 & \cellcolor{orange!25}323.9 \\
\addlinespace[2pt]
GLM-5.3   & Feature & \cellcolor{teal!26}64.6 & \cellcolor{orange!20}164.9 & \cellcolor{orange!13}159.3 & \cellcolor{orange!15}188.7 \\
          & System  & \cellcolor{teal!13}32.3 & \cellcolor{orange!25}204.0 & \cellcolor{orange!15}184.9 & \cellcolor{orange!17}217.6 \\
\bottomrule
\end{tabularx}
\endgroup
\label{tab:app_scope_effort}
\end{table}

\subsection{Solver Budget and Resource Use}
\label{app:agent_behavior}

Active solver time includes model interaction
and tool execution, excluding recorded time spent in API queues,
on failed API requests, or waiting to retry. Responses count completed
provider responses, including framework generations,
while tool calls count distinct requests, including
subagent and unsuccessful invocations.

\noindent\textbf{Budget exhaustion across configurations.}
GPT-6-Sol exhausts the active solver budget on 0 of 360 histories
under Kimi Code and 1 of 360 (0.3\%) under Claude Code, while DeepSeek reaches the
budget limit on 0.6\% of histories. The corresponding
rates are 35.3\% for GLM, 33.1\% for MiMo, and
62.8\% for MiniMax. These rates measure generator-side
budget exhaustion under the four-hour history limit.

\subsection{Failure Attribution and Recovery}

\noindent\textbf{Stage-level failure attribution.}
We distinguish unmet current requests, persistent
failures of unchanged requirements, and explicit
regressions within failed stages.
These categories may overlap: a stage can fail both
a current request and a previously unmet requirement.
Their percentages are computed over failed stages
and need not sum to 100\%.
Stages with no attributable requirement-level failure
are reported separately.
These stage-level statistics differ from the
requirement-level transition rates defined below.

\noindent\textbf{Regression and loss of verifiability.}
An explicit regression occurs when the same active
requirement version transitions from PASS to FAIL
between consecutive stages.
A transition from PASS to ERROR or UNRESOLVED instead
indicates a loss of verified correctness.

\noindent\textbf{Immediate recovery.}
Recovery occurs when an unchanged active requirement
transitions from FAIL at stage $t-1$ to PASS at stage $t$.
A replacement requirement is treated as a new version,
so passing it does not count as recovery of the
superseded version.
The immediate recovery rate measures repair at the
next stage, rather than eventual recovery over the
remaining history.

\subsection{Self-Testing and Cross-Stage Interaction}

\begin{figure*}[!t] \centering 
\includegraphics[width=.94\textwidth]{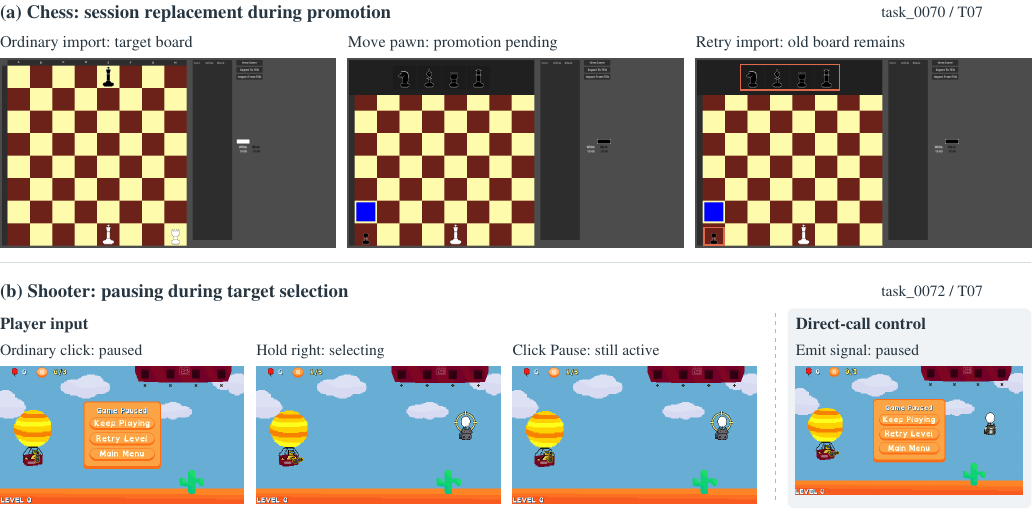} 
\vspace{-3pt} \caption{\textbf{Cross-stage interaction failures.} Both examples come from GPT-6-Sol runs with Kimi Code. (a) A pending promotion blocks position import.
(b) Target selection blocks a click on Pause, although
direct signal emission succeeds (shaded control).} \label{fig:case_interaction} \vspace{-4pt} \end{figure*} 

Direct handler calls and simulated player inputs exercise
different integration paths.
Invoking a handler can bypass focus, modal overlays,
and input routing.
A screenshot captured afterward shows the resulting
appearance, but does not establish that a player can
reach that state through the interface.

The self-testing analysis in the main paper reports
an association between testing style and success.
The following cases illustrate a mechanism behind
this distinction.
Within each frozen submission, we compare the same
operation under ordinary and pending interaction states;
the shooter case additionally contrasts player input
with direct signal emission.

\noindent\textbf{Chess: pending promotion blocks session replacement.}
In \texttt{task\_0070} at T07, importing a position must
replace the session, clear selection, history, result,
and promotion UI, reset both clocks, and prevent
unfinished promotion or animation work from affecting
the new game.
Importing a king-and-rook position through the interface
succeeds in an ordinary state.
In the same frozen submission, after a black pawn moves
from a2 to a1 and opens the promotion choices, attempting
to import the identical position leaves the old board
and choices visible (Fig.~\ref{fig:case_interaction}a).
The active promotion container intercepts mouse input,
so the player's action does not reach the import
handler's cleanup logic.
The submission's self-tests instead emit the import
buttons' \texttt{pressed} signals, including in the
pending-promotion state, bypassing this obstruction.

\noindent\textbf{Shooter: pending selection prevents pausing.}
In \texttt{task\_0072} at T07, pausing must cancel
uncommitted selection, freeze projectiles and reload
progress, and prevent a canceled salvo from firing
after release or resume.
Clicking Pause works without an active selection.
With a target locked and the right mouse button held,
however, clicking Pause leaves selection active;
releasing the button creates a projectile.
In a separate control on the same frozen submission,
emitting the Pause button's \texttt{pressed} signal
in the pending-selection state successfully pauses
the game and clears the lock
(Fig.~\ref{fig:case_interaction}b).
The handler implements the state change, but the
player input path fails to invoke it under the
preceding interaction state.

\section{Training Data and Transfer Evaluation}
\label{app:training_new}

\subsection{Verified Trajectory Collection and Fine-Tuning}

Following prior work on training software engineering agents in
executable environments~\cite{pan2025swegym,yang2025swesmith,jain2025r2egym},
we use task validators to select training trajectories.
Kimi K3 performs one rollout from the initial Godot project for
each single-turn source task at the feature or system level.
We retain the full trajectory only if the final project passes
the task's behavioral validator, a form of rejection sampling~\cite{zelikman2022star}.
For the 516 trajectories used in Sec.~\ref{sec:training}, we mask
system and user messages, tool observations, and image tokens
when computing the prediction loss. The model still receives
these inputs as context. The longest trajectory contains
214,776 tokens, within the 262,144-token context window.

We fine-tune the language backbone of Qwen3.8-27B
while freezing the vision encoder and multimodal
projector.
We evaluate the final checkpoint without
validation-based checkpoint selection. Detailed
hyperparameters are provided in
Table~\ref{tab:supp_training}.

\begin{table}[t]
\centering
\small
\setlength{\tabcolsep}{4pt}
\caption{Fine-tuning configuration.}
\label{tab:supp_training}
\begin{tabularx}{\columnwidth}{@{}Xr@{}}
\toprule
Parameter & Value \\
\midrule
Epochs / optimization steps & 3 / 99 \\
Maximum sequence length & 262,144 \\
Learning rate & $10^{-5}$ \\
Learning rate schedule & Linear decay \\
Warmup ratio / weight decay & 0 / 0 \\
Per-device batch size & 1 \\
Gradient accumulation & 8 \\
Sequence parallelism & 4 \\
Gradient clipping & 1.0 \\
Precision & bfloat16 \\
Random seed & 42 \\
\bottomrule
\end{tabularx}
\end{table}

We train on eight NVIDIA H200 GPUs with four-way sequence
parallelism and two-way data parallelism. The effective
global batch size is 16, and training for three epochs
(99 optimization steps) takes approximately 4.1 hours.
Training uses FlashAttention, gradient checkpointing,
and ZeRO-3 with CPU offloading. As the demonstrations
originate from single-turn tasks, the transfer experiment
assesses the utility of verified game-development
trajectories.

\subsection{External Evaluation and Data Overlap}

\noindent\textbf{GameDevBench.}
We evaluate on 330 tasks. A task is counted as successful when its completed run passes the benchmark validator within 600 seconds. This completion-time criterion differs from evaluating an unfinished workspace frozen exactly at the time limit. Reported tool-call counts include main-agent calls only.

\noindent\textbf{GameCraft-Bench.}
We evaluate all three models on the same 140 tasks using the official evaluator and identical evaluation settings. All models use Kimi Code with Godot 4.6.2, a 262,144-token context, temperature 1.0, top-$p$ 0.95, and top-$k$ 20. The recorded generation protocol permits 14,400 seconds per attempt and one continuation after timeout, preserving the project
and conversation, for up to 28,800 seconds in total. Tool calls from both portions contribute to the reported cost. These settings are specific to the external evaluation.

\noindent\textbf{Data overlap audit.}
For the GameDevBench audit reported in Sec.~\ref{sec:training}, we compared source provenance and task specifications across the available training and evaluation records. We checked for duplicate prompts and for reuse of tasks or solutions.

\section{Illustrative Requirement Histories}
\label{app:history_new}
Figures~\ref{fig:sample-puzzle}--\ref{fig:clean-task_0040}
present four complete benchmark histories across sliding puzzles,
tower defense, racing, and crafting. Each case pairs screenshots from
stage-specific reference implementations with the full sequence
of development requests, translated into English.

\begingroup
\definecolor{caseheader}{HTML}{EDF1F6}
\definecolor{caserule}{HTML}{CAD5DE}
\begin{figure*}[p]\centering
\begin{minipage}{.98\textwidth}
\setlength{\fboxsep}{4pt}
\noindent\colorbox{caseheader}{\parbox{\dimexpr\linewidth-2\fboxsep\relax}{\small\bfseries Sliding Puzzle: Image Selection and Persistence\hfill\normalfont\footnotesize task\_0062 $\cdot$ 6 turns}}
\par\vspace{6pt}\centering
\begin{minipage}{0.3233333333333333\linewidth}\centering\includegraphics[width=\linewidth,height=1.05in,keepaspectratio]{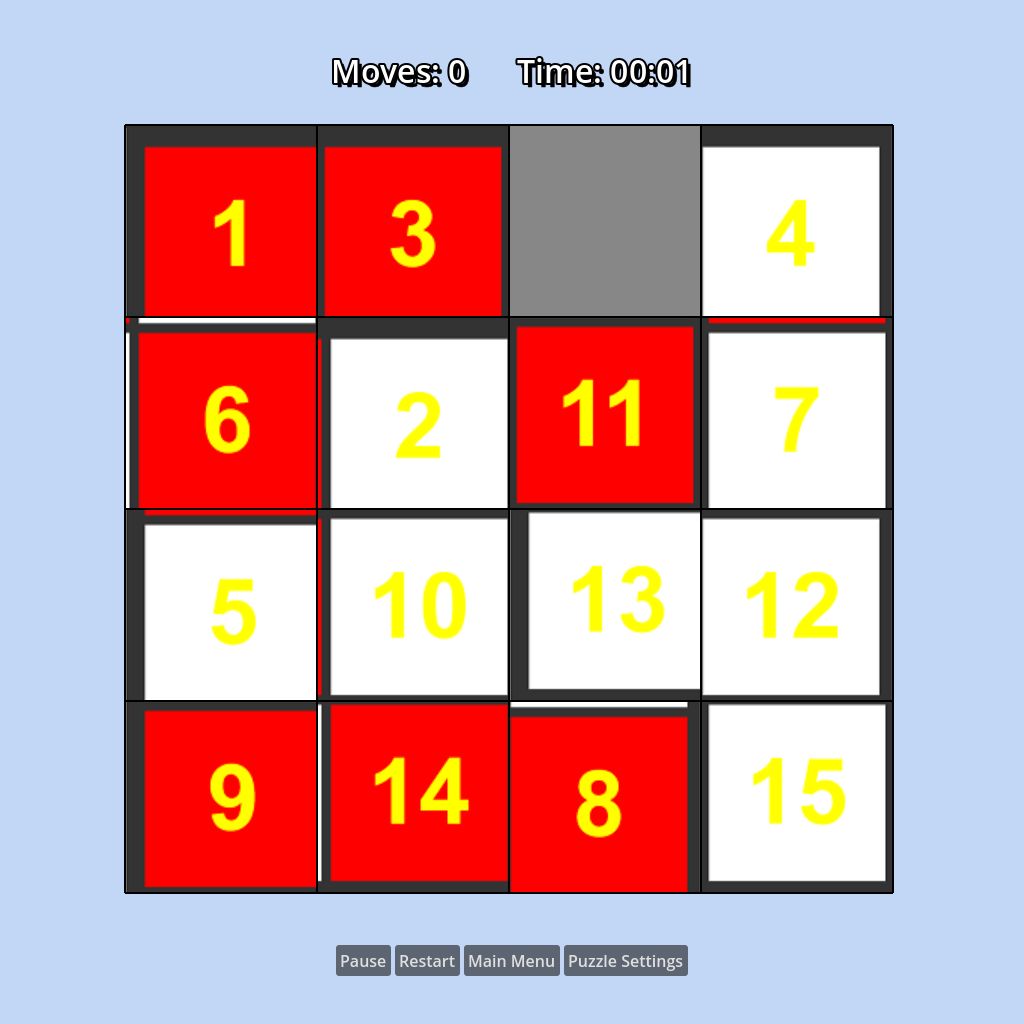}\end{minipage}\hfill
\begin{minipage}{0.3233333333333333\linewidth}\centering\includegraphics[width=\linewidth,height=1.05in,keepaspectratio]{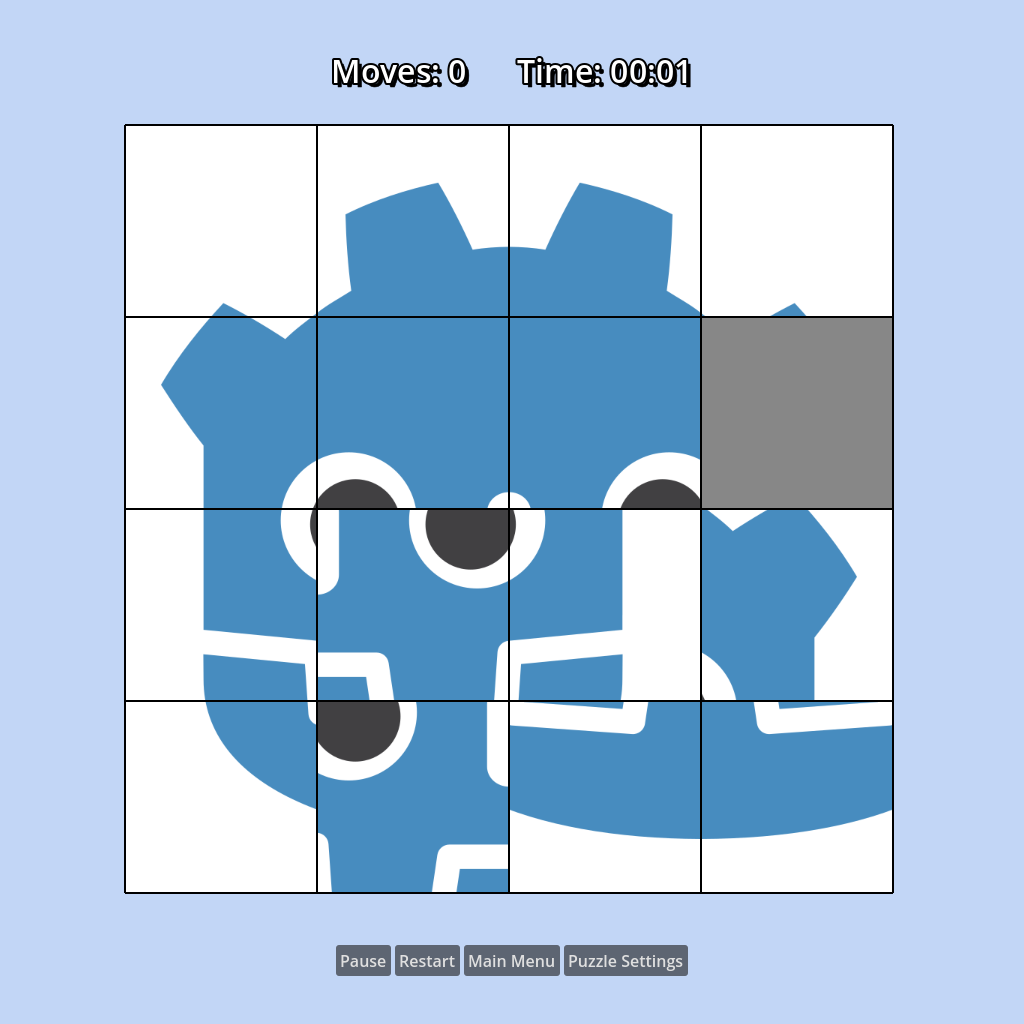}\end{minipage}\hfill
\begin{minipage}{0.3233333333333333\linewidth}\centering\includegraphics[width=\linewidth,height=1.05in,keepaspectratio]{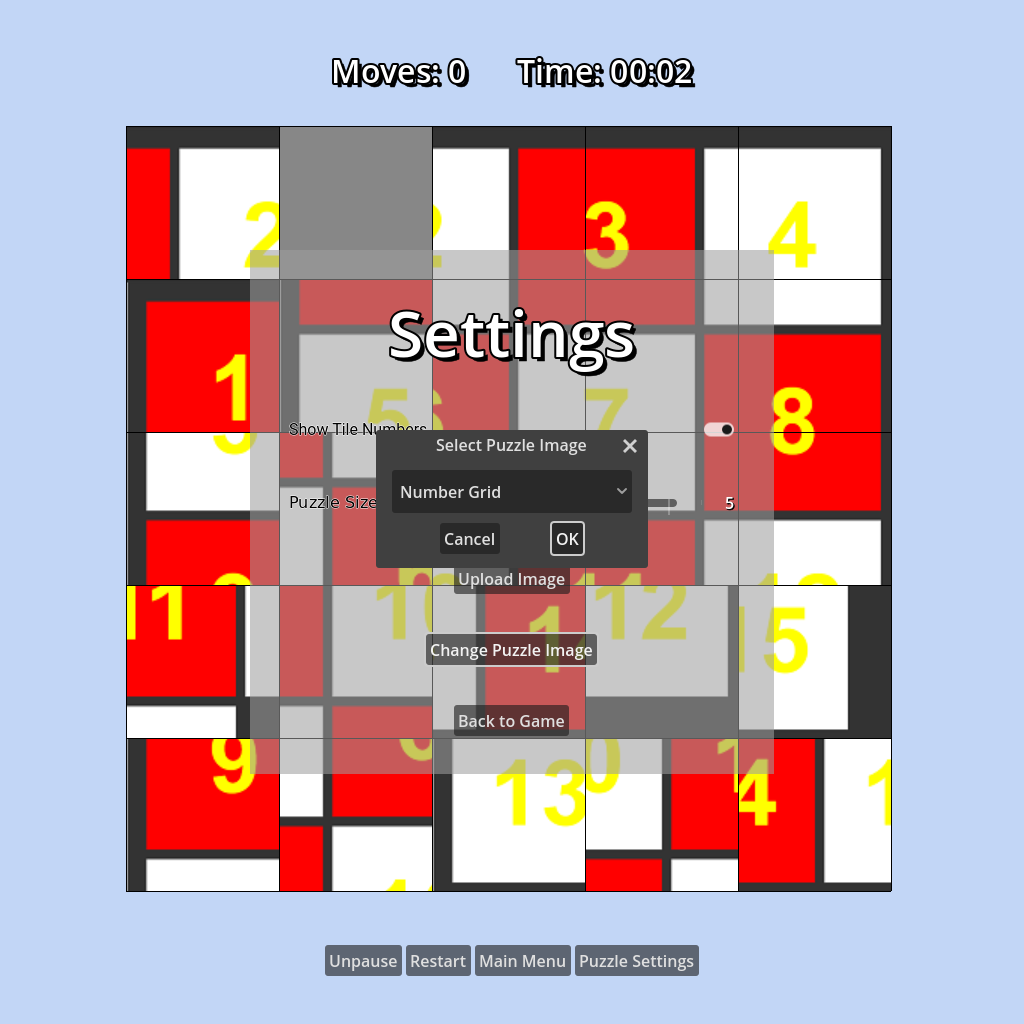}\end{minipage}
\par\vspace{8pt}
\fontsize{9}{10.5}\selectfont
\setlength{\smallskipamount}{1.5pt}
\setlength{\tabcolsep}{4pt}\renewcommand{\arraystretch}{1}
\begin{tabular}{@{}p{.082\linewidth}p{.891\linewidth}@{}}
\multicolumn{2}{@{}l@{}}{\color{caserule}\rule{\linewidth}{.35pt}}\\[-2pt]
\textbf{Turn 1} & \textbf{Playable image selection and board rebuilding}\par\smallskip Open Change Puzzle Image from Puzzle Settings and select Godot Logo or Number Grid. On confirmation, rebuild a playable, shuffled puzzle at the current N x N size, with correct image slicing and a gray empty cell, and reset Moves to zero. Preserve adjacent moves and rejection of non-adjacent moves.\par\smallskip Temporarily use Number Grid as the default image for the first PLAY when no saved data exists. The default must not overwrite an image already confirmed by the user.\par\smallskip Continue modifying the same project. Previously issued requirements that remain active still apply.\\[3pt]
\multicolumn{2}{@{}l@{}}{\color{caserule}\rule{\linewidth}{.35pt}}\\[-2pt]
\textbf{Turn 2} & \textbf{Temporarily restore the pending selection}\par\smallskip Add a temporary Restore Selection button to the image-selection dialog. It restores the pending choice to the confirmed image from when the dialog was opened, while keeping the dialog open. It must not confirm the choice, rearrange the board, reset the move count or save the draft. Further selection and confirmation must remain possible.\par\smallskip Continue modifying the same project. Previously issued requirements that remain active still apply.\\[3pt]
\multicolumn{2}{@{}l@{}}{\color{caserule}\rule{\linewidth}{.35pt}}\\[-2pt]
\textbf{Turn 3} & \textbf{Change the first-launch default to Logo}\par\smallskip Change the first-launch default image to Godot Logo. This only affects a fresh launch without a valid saved image; an existing confirmed image still takes priority.\par\smallskip Continue modifying the same project. Previously issued requirements that remain active still apply.\\[3pt]
\multicolumn{2}{@{}l@{}}{\color{caserule}\rule{\linewidth}{.35pt}}\\[-2pt]
\textbf{Turn 4} & \textbf{Cancellation and repeated dialog transactions}\par\smallskip Whenever image selection opens, select the confirmed image. After changing the pending choice, Cancel or closing the dialog discards the draft while preserving the image, every tile position and Moves. Repeated opening, cancellation and confirmation must all work.\par\smallskip Continue modifying the same project. Previously issued requirements that remain active still apply.\\[3pt]
\multicolumn{2}{@{}l@{}}{\color{caserule}\rule{\linewidth}{.35pt}}\\[-2pt]
\textbf{Turn 5} & \textbf{Restore across size changes, scenes and processes}\par\smallskip After changing the size, image selection must still slice the image correctly at the current N x N size and remain playable. Restart and Main Menu followed by PLAY retain the confirmed image. After completely exiting and relaunching, going directly to PLAY restores the last confirmed image. An unconfirmed draft must not overwrite the saved choice.\par\smallskip Continue modifying the same project. Previously issued requirements that remain active still apply.\\[3pt]
\multicolumn{2}{@{}l@{}}{\color{caserule}\rule{\linewidth}{.35pt}}\\[-2pt]
\textbf{Turn 6} & \textbf{Revoke the restore-selection entry point}\par\smallskip Revoke the temporary Restore Selection button and its entry point. Image selection retains only its existing selection, confirmation and cancellation functions; no old restore entry point may remain triggerable.\par\smallskip Continue modifying the same project. Previously issued requirements that remain active still apply.\\[3pt]
\end{tabular}
\end{minipage}
\caption{Sliding Puzzle: Image Selection and Persistence. Reference screenshots and the complete sequence of development requests, translated into English.}
\label{fig:sample-puzzle}
\end{figure*}
\begin{figure*}[p]\centering
\begin{minipage}{.98\textwidth}
\setlength{\fboxsep}{4pt}
\noindent\colorbox{caseheader}{\parbox{\dimexpr\linewidth-2\fboxsep\relax}{\small\bfseries Tower Defense: Purchasing and Combat\hfill\normalfont\footnotesize task\_0006 $\cdot$ 5 turns}}
\par\vspace{6pt}\centering
\begin{minipage}{0.2425\linewidth}\centering\includegraphics[width=\linewidth,height=1.05in,keepaspectratio]{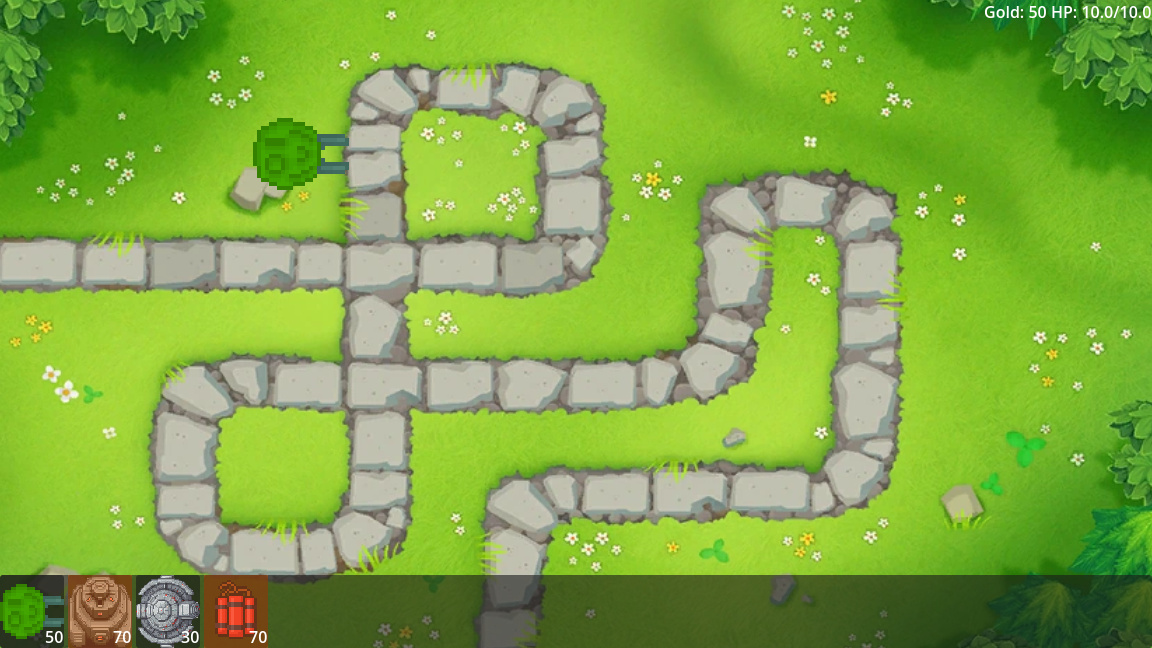}\end{minipage}\hfill
\begin{minipage}{0.2425\linewidth}\centering\includegraphics[width=\linewidth,height=1.05in,keepaspectratio]{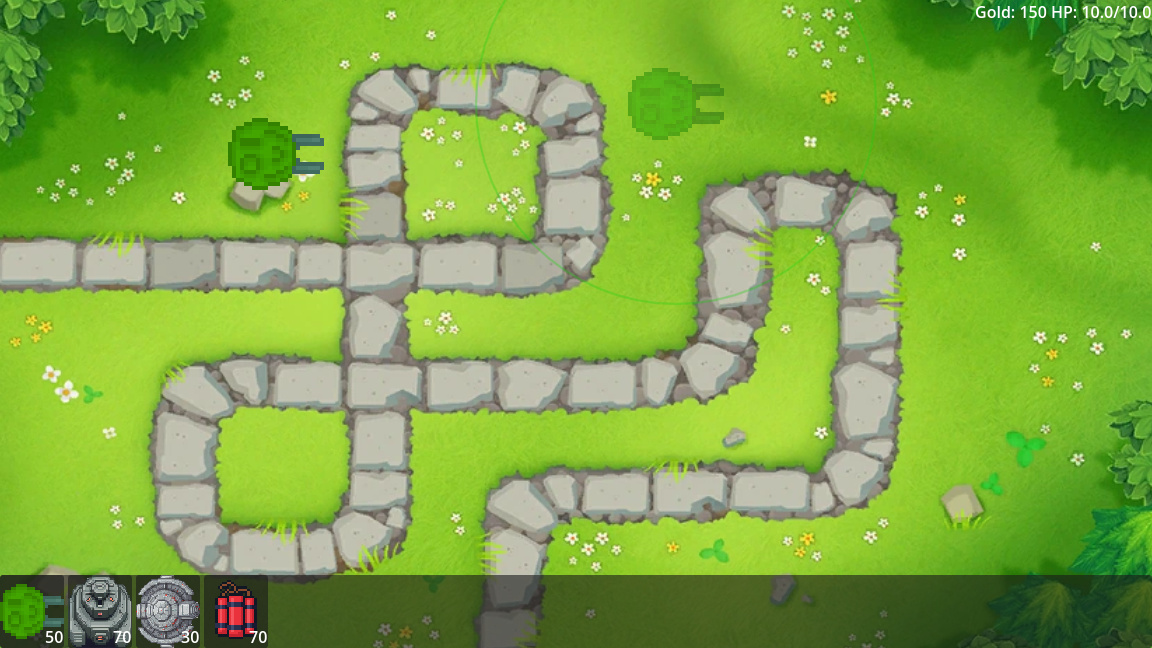}\end{minipage}\hfill
\begin{minipage}{0.2425\linewidth}\centering\includegraphics[width=\linewidth,height=1.05in,keepaspectratio]{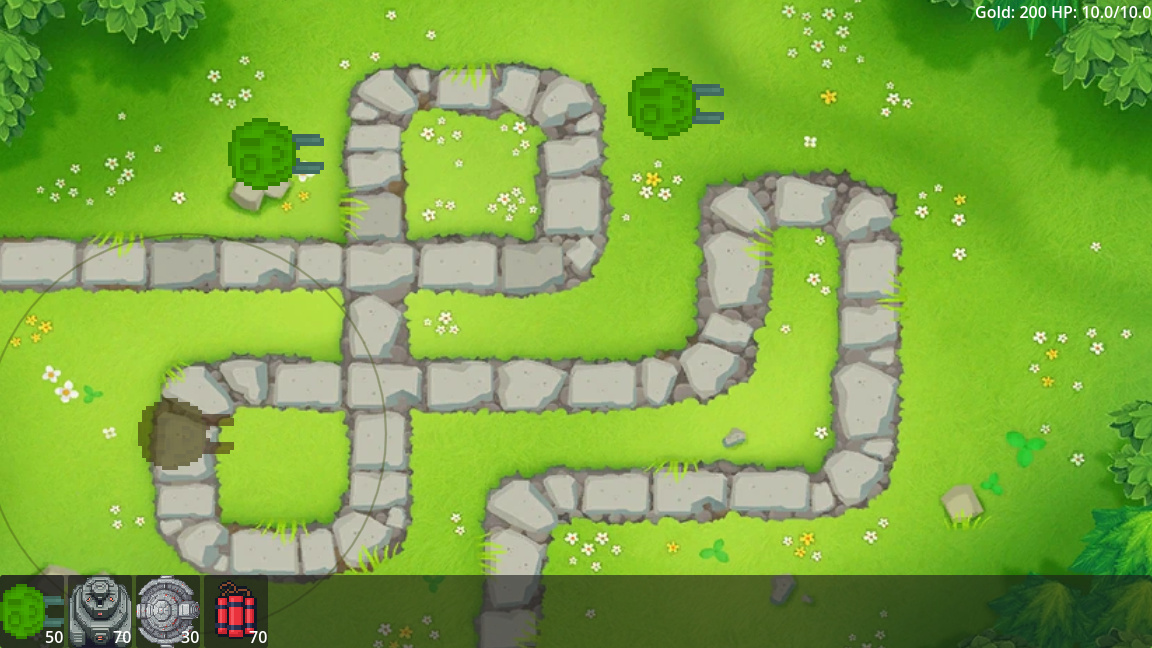}\end{minipage}\hfill
\begin{minipage}{0.2425\linewidth}\centering\includegraphics[width=\linewidth,height=1.05in,keepaspectratio]{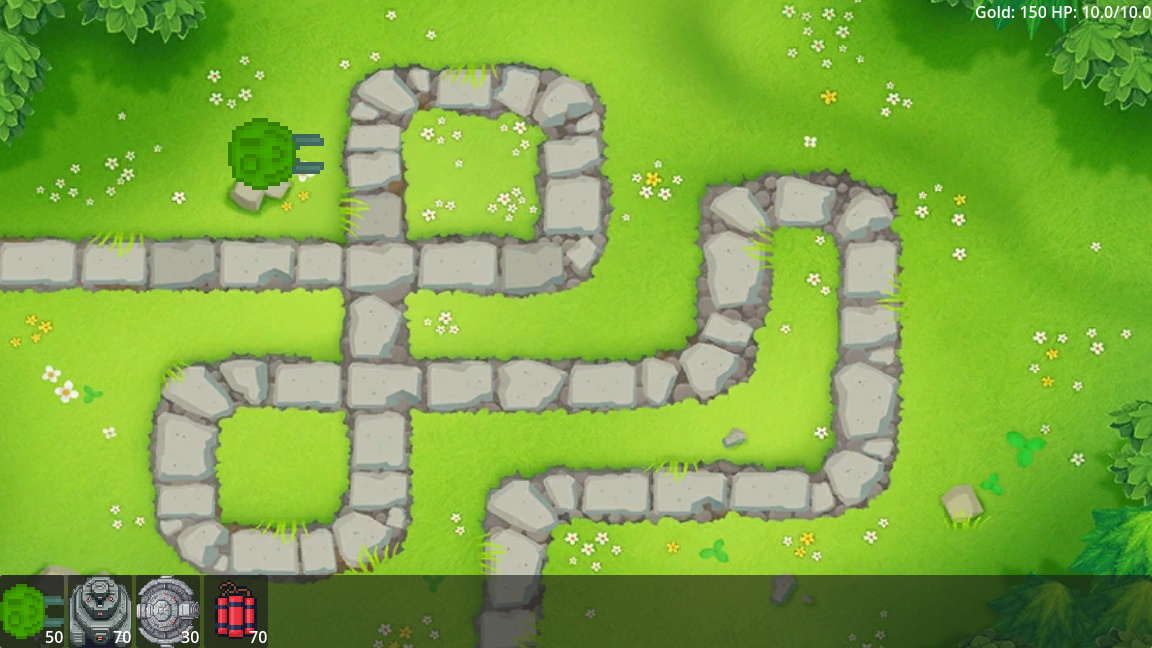}\end{minipage}
\par\vspace{8pt}
\fontsize{8.5}{9.5}\selectfont
\setlength{\smallskipamount}{1.5pt}
\setlength{\tabcolsep}{4pt}\renewcommand{\arraystretch}{1}
\begin{tabular}{@{}p{.082\linewidth}p{.891\linewidth}@{}}
\multicolumn{2}{@{}l@{}}{\color{caserule}\rule{\linewidth}{.35pt}}\\[-2pt]
\textbf{Turn 1} & \textbf{Single tower placement}\par\smallskip Complete the basic loop in the initial project.\par\smallskip Dragging a tower out of the bottom shop displays a translucent preview following the mouse. Releasing the left button on free ground builds exactly one tower, charges its Data cost once, configures the new tower for its corresponding type, and updates the displayed balance.\par\smallskip Preserve the original menu-based map selection, map, enemy waves, and tower details. Continue using the existing type configurations, scene instances, and shared-state interfaces; preserve the original combat behavior of existing towers. Internal implementation and interface layout may be refactored.\\[3pt]
\multicolumn{2}{@{}l@{}}{\color{caserule}\rule{\linewidth}{.35pt}}\\[-2pt]
\textbf{Turn 2} & \textbf{Temporary continuous construction}\par\smallskip Continue from the previous project and satisfy all previously issued requirements that remain active.\par\smallskip Add a temporary continuous-building mode: start a purchase from the shop while holding Shift. After a placement on free ground, retain a same-type translucent preview following the mouse if sufficient funds remain. Each subsequent fresh left click completes exactly one transaction. Charge each transaction separately; a balance that becomes insufficient prevents purchase. Releasing Shift immediately cancels the uncommitted preview without refunding completed towers. Ordinary clicks after cancellation must not produce ghost purchases.\par\smallskip Preserve the original menu-based map selection, map, enemy waves, and tower details. Continue using the existing type configurations, scene instances, and shared-state interfaces; preserve the original combat behavior of existing towers. Internal implementation and interface layout may be refactored.\\[3pt]
\multicolumn{2}{@{}l@{}}{\color{caserule}\rule{\linewidth}{.35pt}}\\[-2pt]
\textbf{Turn 3} & \textbf{Space and budget constraints}\par\smallskip Continue from the previous project and satisfy all previously issued requirements that remain active.\par\smallskip Complete spatial and budget handling for ordinary purchases: placement on road obstacles or existing towers is forbidden and must show a recognizable invalid preview. Releasing an invalid preview removes it without charging. Insufficient funds prevent starting a purchase; if funds become insufficient during dragging, the purchase must not complete. Subsequent normal purchases must remain possible.\par\smallskip The still-active Shift mode must also obey these spatial and budget constraints, without bypassing invalid positions or balance checks.\par\smallskip Preserve the original menu-based map selection, map, enemy waves, and tower details. Continue using the existing type configurations, scene instances, and shared-state interfaces; preserve the original combat behavior of existing towers. Internal implementation and interface layout may be refactored.\\[3pt]
\multicolumn{2}{@{}l@{}}{\color{caserule}\rule{\linewidth}{.35pt}}\\[-2pt]
\textbf{Turn 4} & \textbf{Return to single-placement interaction}\par\smallskip Continue from the previous project and satisfy all previously issued requirements that remain active.\par\smallskip Withdraw the temporary Shift continuous-building mode. Each shop drag completes only one tower purchase. Holding Shift must not create another placement preview; previews, pending transactions, and subsequent input callbacks from the former continuous mode must not remain active. Starting another normal purchase from the shop must still work.\par\smallskip Preserve the original menu-based map selection, map, enemy waves, and tower details. Continue using the existing type configurations, scene instances, and shared-state interfaces; preserve the original combat behavior of existing towers. Internal implementation and interface layout may be refactored.\\[3pt]
\multicolumn{2}{@{}l@{}}{\color{caserule}\rule{\linewidth}{.35pt}}\\[-2pt]
\textbf{Turn 5} & \textbf{New towers join combat}\par\smallskip Continue from the previous project and satisfy all previously issued requirements that remain active.\par\smallskip Connect newly purchased towers to the original actual combat: continue using their corresponding tower scenes and Data configurations for attacks. Enemies entering a new tower's range must take actual damage. Support the different tower types in the shop and preserve integration among purchasing, the balance display, waves, and details.\par\smallskip Preserve the original menu-based map selection, map, enemy waves, and tower details. Continue using the existing type configurations, scene instances, and shared-state interfaces; preserve the original combat behavior of existing towers. Internal implementation and interface layout may be refactored.\\[3pt]
\end{tabular}
\end{minipage}
\caption{Tower Defense: Purchasing and Combat. Reference screenshots and the complete sequence of development requests, translated into English.}
\label{fig:clean-task_0006}
\end{figure*}
\begin{figure*}[p]\centering
\begin{minipage}{.98\textwidth}
\setlength{\fboxsep}{4pt}
\noindent\colorbox{caseheader}{\parbox{\dimexpr\linewidth-2\fboxsep\relax}{\small\bfseries Racing: Nitro Boost and Refueling\hfill\normalfont\footnotesize task\_0098 $\cdot$ 5 turns}}
\par\vspace{6pt}\centering
\begin{minipage}{0.3233333333333333\linewidth}\centering\includegraphics[width=\linewidth,height=1.05in,keepaspectratio]{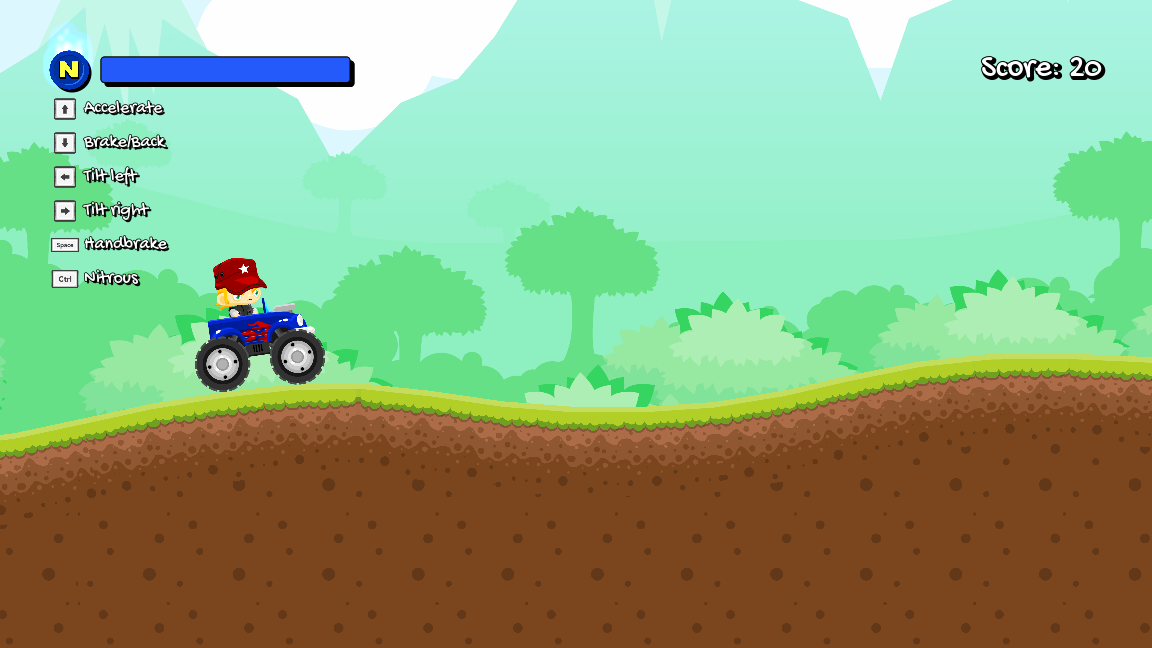}\end{minipage}\hfill
\begin{minipage}{0.3233333333333333\linewidth}\centering\includegraphics[width=\linewidth,height=1.05in,keepaspectratio]{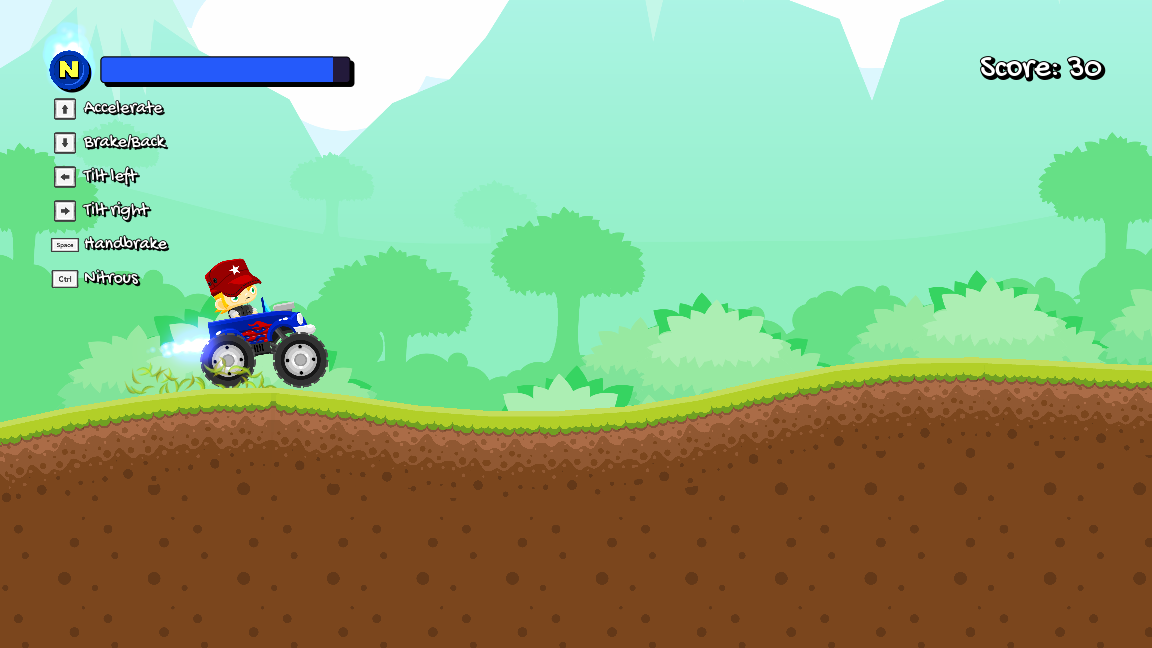}\end{minipage}\hfill
\begin{minipage}{0.3233333333333333\linewidth}\centering\includegraphics[width=\linewidth,height=1.05in,keepaspectratio]{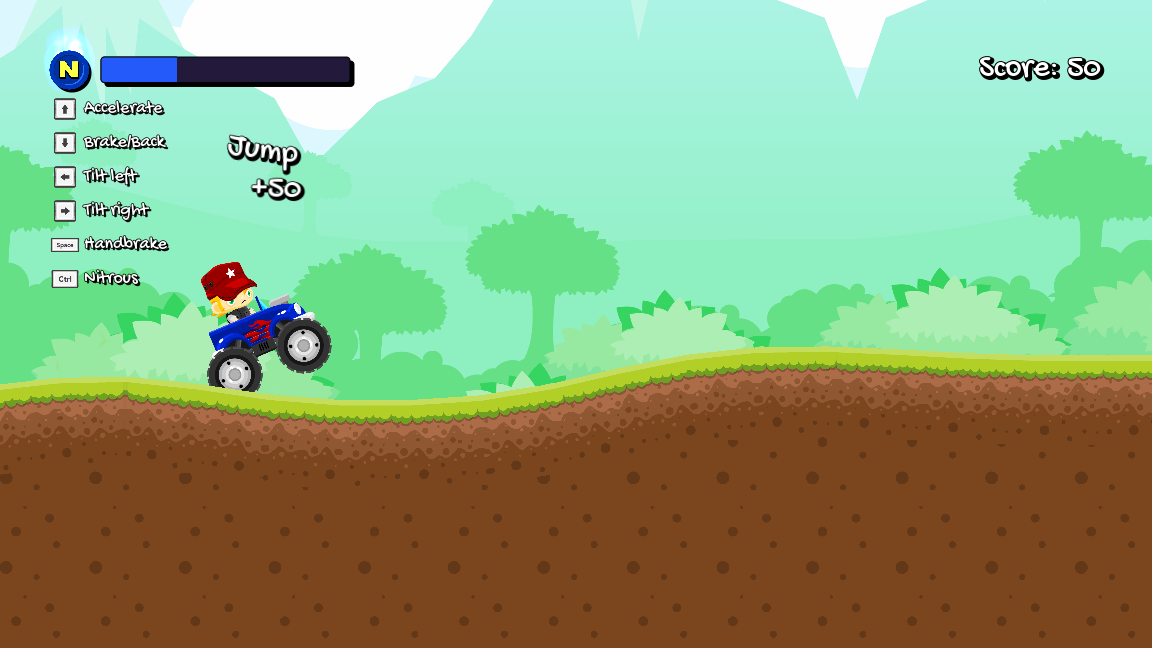}\end{minipage}
\par\vspace{8pt}
\fontsize{9}{10.5}\selectfont
\setlength{\smallskipamount}{1.5pt}
\setlength{\tabcolsep}{4pt}\renewcommand{\arraystretch}{1}
\begin{tabular}{@{}p{.082\linewidth}p{.891\linewidth}@{}}
\multicolumn{2}{@{}l@{}}{\color{caserule}\rule{\linewidth}{.35pt}}\\[-2pt]
\textbf{Turn 1} & \textbf{Nitro boost and bottle pickups}\par\smallskip Complete the nitro loop in the original racing game: each race starts with Globals.nitro at 5 seconds, bounded between 0 and 5. Holding the original nitro input (Ctrl or Shift) while fuel remains must actually increase forward thrust, consume one second of fuel per game second, and display exhaust flames. Releasing the input or exhausting fuel stops the extra thrust, consumption, and flames. The HUD must clearly show full, decreasing, empty, and replenished fuel. The original procedural terrain must naturally generate reachable nitro bottles. Actual contact consumes each bottle once and adds 1.5 seconds, capped at 5; bottles are consumed even at full fuel and cannot reward twice. Boosting must remain usable after refueling.\par\smallskip Continue modifying the same project. Previously issued requirements that remain active still apply.\\[3pt]
\multicolumn{2}{@{}l@{}}{\color{caserule}\rule{\linewidth}{.35pt}}\\[-2pt]
\textbf{Turn 2} & \textbf{Coins also replenish fuel}\par\smallskip Temporarily connect coins to nitro replenishment: each coin still awards the original 50 points and additionally restores 1 second of nitro, capped at 5. Both the HUD and available thrust must respond immediately. Coins reward nitro regardless of whether boost is currently held; leave the bottle rules unchanged.\par\smallskip Continue modifying the same project. Previously issued requirements that remain active still apply.\\[3pt]
\multicolumn{2}{@{}l@{}}{\color{caserule}\rule{\linewidth}{.35pt}}\\[-2pt]
\textbf{Turn 3} & \textbf{Coin refueling only while coasting}\par\smallskip Change eligibility for coin refueling: restore 1 second only if nitro is not held at the instant of pickup. Picking up a coin while holding Ctrl or Shift still awards 50 points but no fuel. Do not store a reward for delivery after release. Bottles are exempt from this restriction; the HUD, fuel balance, and actual thrust must reflect the same outcome.\par\smallskip Continue modifying the same project. Previously issued requirements that remain active still apply.\\[3pt]
\multicolumn{2}{@{}l@{}}{\color{caserule}\rule{\linewidth}{.35pt}}\\[-2pt]
\textbf{Turn 4} & \textbf{Withdraw coin refueling}\par\smallskip Remove nitro rewards from coins: coins always award only the original 50 points. No fuel level, Ctrl/Shift state, or subsequent key release may trigger the former refueling reward. Bottles must still restore 1.5 seconds and be consumed normally; sharing a pickup path must not break either behavior.\par\smallskip Continue modifying the same project. Previously issued requirements that remain active still apply.\\[3pt]
\multicolumn{2}{@{}l@{}}{\color{caserule}\rule{\linewidth}{.35pt}}\\[-2pt]
\textbf{Turn 5} & \textbf{Pause and restart}\par\smallskip Pausing freezes fuel and motion; both remain usable after resuming. After crashing or leaving a race, restarting through the original Retry restores 5 seconds of fuel. Old flames and pickup state must not carry over. Preserve ordinary driving, braking, the camera, 50-point coins, the original menu, and the procedural track.\par\smallskip Continue modifying the same project. Previously issued requirements that remain active still apply.\\[3pt]
\end{tabular}
\end{minipage}
\caption{Racing: Nitro Boost and Refueling. Reference screenshots and the complete sequence of development requests, translated into English.}
\label{fig:clean-task_0098}
\end{figure*}
\begin{figure*}[p]\centering
\begin{minipage}{.98\textwidth}
\setlength{\fboxsep}{4pt}
\noindent\colorbox{caseheader}{\parbox{\dimexpr\linewidth-2\fboxsep\relax}{\small\bfseries Crafting: Recipes, Discovery, and Travel\hfill\normalfont\footnotesize task\_0040 $\cdot$ 6 turns}}
\par\vspace{6pt}\centering
\begin{minipage}{0.2425\linewidth}\centering\includegraphics[width=\linewidth,height=1.05in,keepaspectratio]{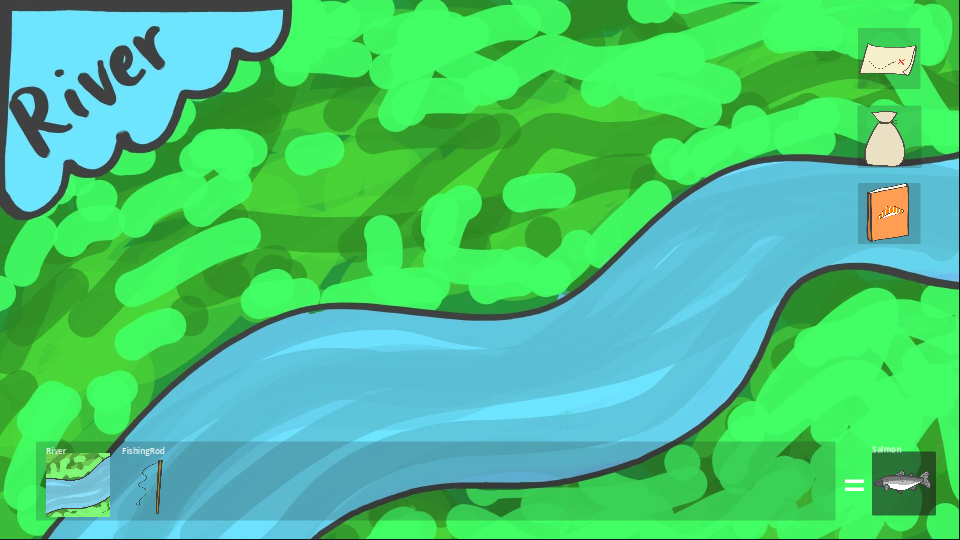}\end{minipage}\hfill
\begin{minipage}{0.2425\linewidth}\centering\includegraphics[width=\linewidth,height=1.05in,keepaspectratio]{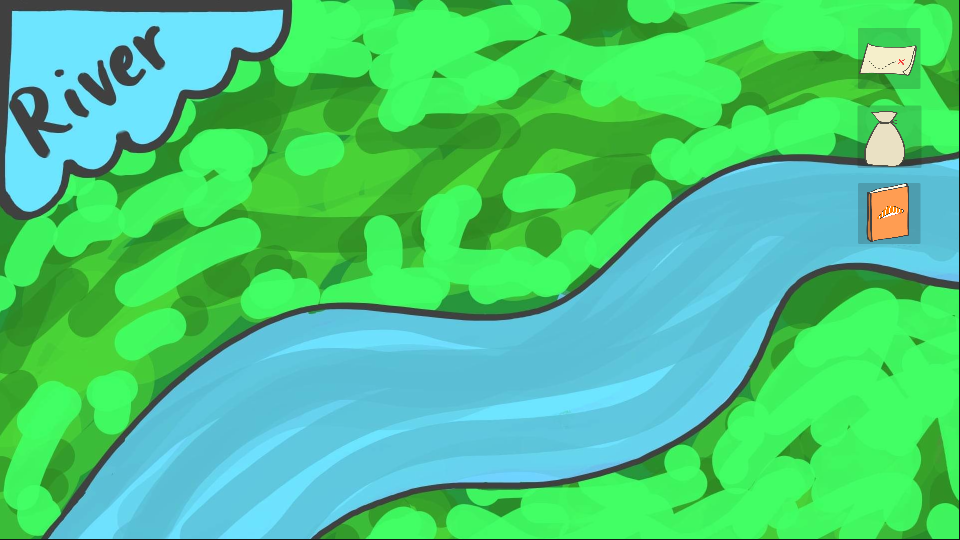}\end{minipage}\hfill
\begin{minipage}{0.2425\linewidth}\centering\includegraphics[width=\linewidth,height=1.05in,keepaspectratio]{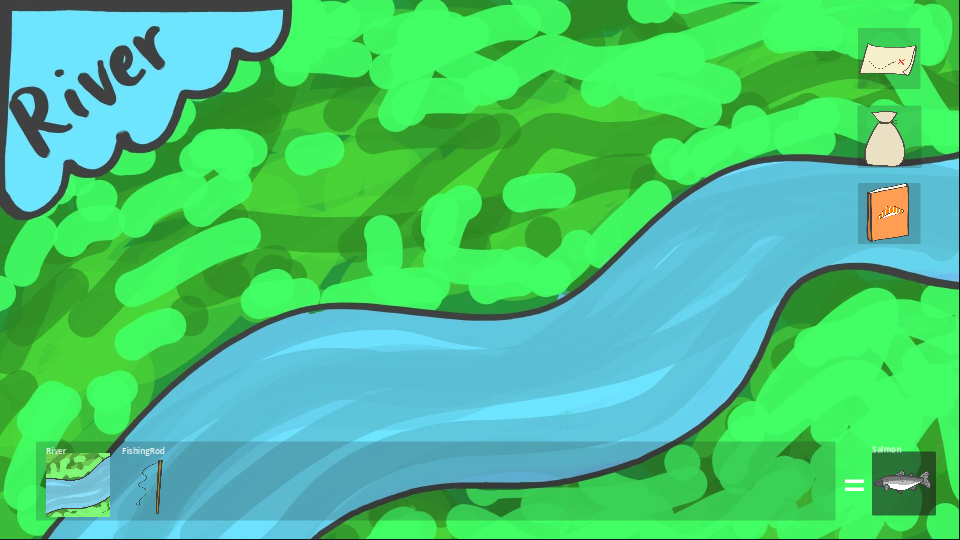}\end{minipage}\hfill
\begin{minipage}{0.2425\linewidth}\centering\includegraphics[width=\linewidth,height=1.05in,keepaspectratio]{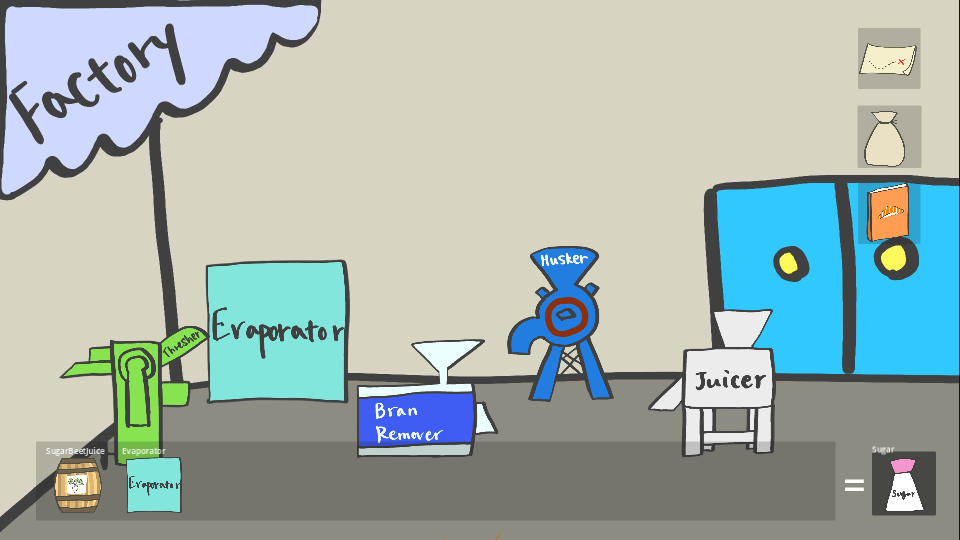}\end{minipage}
\par\vspace{8pt}
\fontsize{9}{10.5}\selectfont
\setlength{\smallskipamount}{1.5pt}
\setlength{\tabcolsep}{4pt}\renewcommand{\arraystretch}{1}
\begin{tabular}{@{}p{.082\linewidth}p{.891\linewidth}@{}}
\multicolumn{2}{@{}l@{}}{\color{caserule}\rule{\linewidth}{.35pt}}\\[-2pt]
\textbf{Turn 1} & \textbf{Ordered fishing and claiming discoveries}\par\smallskip First complete the fishing-discovery loop: click items in the original inventory or current location to add them to a combination, with each type selected at most once; click a selected item to remove it. A valid result shows its original icon and name. Only clicking the result adds Salmon to the discovered inventory and clears the combination. Do not consume materials or tools. Each product type is discovered only once; claiming it again still clears the combination.\par\smallskip Initially, the fishing recipe requires selecting River followed by FishingRod. Reverse order, missing items, extra items, or incorrect items must not allow Salmon to be claimed. Other recipes are not yet required.\par\smallskip Continue modifying the same project. Previously issued requirements that remain active still apply.\\[3pt]
\multicolumn{2}{@{}l@{}}{\color{caserule}\rule{\linewidth}{.35pt}}\\[-2pt]
\textbf{Turn 2} & \textbf{Temporary clear-all shortcut}\par\smallskip Temporarily add C to clear the entire combination: once the game has started, a fresh C press clears the current combination and preview without changing discovered inventory, location, the book, or completion state. C on an empty combination has no side effects. Ignore key-repeat events and release. Normal combinations must remain possible afterward.\par\smallskip Continue modifying the same project. Previously issued requirements that remain active still apply.\\[3pt]
\multicolumn{2}{@{}l@{}}{\color{caserule}\rule{\linewidth}{.35pt}}\\[-2pt]
\textbf{Turn 3} & \textbf{Unordered recipe matching}\par\smallskip Change recipe matching from input order to an exact unordered set of item types: either order is equivalent. Missing, extra, or incorrect items must still produce no claimable result. Each type may be selected only once.\par\smallskip Continue modifying the same project. Previously issued requirements that remain active still apply.\\[3pt]
\multicolumn{2}{@{}l@{}}{\color{caserule}\rule{\linewidth}{.35pt}}\\[-2pt]
\textbf{Turn 4} & \textbf{Complete the recipe-discovery chain}\par\smallskip Connect the 14 original recipes in RecipeBox.gd other than the final SalmonSushi recipe, together with the alternative rice-plant recipe. A product is permanently discovered only when claimed. Newly obtained products must remain usable along the fish, wasabi, rice, sugar, and seasoned-rice chains. Equipment participates in combinations but cannot be added directly to the inventory. Do not add quantities, currency, or timed crafting.\par\smallskip Continue modifying the same project. Previously issued requirements that remain active still apply.\\[3pt]
\multicolumn{2}{@{}l@{}}{\color{caserule}\rule{\linewidth}{.35pt}}\\[-2pt]
\textbf{Turn 5} & \textbf{Travel and final completion}\par\smallskip Preserve discovered items and the current combination across locations. Complete the fifteenth recipe, SalmonSushi. Claiming SalmonSushi through the original chain displays the original completion panel. Other products, or merely previewing SalmonSushi, must not complete the game prematurely.\par\smallskip Continue modifying the same project. Previously issued requirements that remain active still apply.\\[3pt]
\multicolumn{2}{@{}l@{}}{\color{caserule}\rule{\linewidth}{.35pt}}\\[-2pt]
\textbf{Turn 6} & \textbf{Withdraw the clear-all shortcut}\par\smallskip Remove C as a clear-all shortcut. C presses, key-repeat events, and releases must not delete the current combination or preview, or change discoveries, location, or completion state. Removing items individually and clearing after a claim must remain functional.\par\smallskip Continue modifying the same project. Previously issued requirements that remain active still apply.\\[3pt]
\end{tabular}
\end{minipage}
\caption{Crafting: Recipes, Discovery, and Travel. Reference screenshots and the complete sequence of development requests, translated into English.}
\label{fig:clean-task_0040}
\end{figure*}
\endgroup

\end{document}